\documentclass{article}

\usepackage{microtype}
\usepackage{graphicx}
\usepackage{subcaption}
\usepackage{booktabs} 

\usepackage{hyperref}

\usepackage[preprint]{icml2027}

\usepackage{amsmath}
\usepackage{amssymb}
\usepackage{mathtools}
\usepackage{amsthm}

\usepackage{multirow}
\usepackage{bm}
\DeclareMathOperator{\Tr}{Tr}
\newcommand{\KL}{D_{\mathrm{KL}}}

\newcommand{\swad}{{\scriptsize{+ SWAD}}}

\newcommand{\ours}{ASFP}
\newcommand{\citeay}[2]{(\citeyear{#1})}
\newcommand{\customdashed}{\mbox{\rule[0.5ex]{2.5pt}{0.7pt}\hspace{1pt}\rule[0.5ex]{2.5pt}{0.7pt}\hspace{1pt}\rule[0.5ex]{2.5pt}{0.7pt}}}

\usepackage[capitalize,noabbrev]{cleveref}

\theoremstyle{plain}
\newtheorem{theorem}{Theorem}[section]
\newtheorem{proposition}[theorem]{Proposition}
\newtheorem{lemma}[theorem]{Lemma}

\theoremstyle{definition}

\theoremstyle{remark}

\usepackage[textsize=tiny]{todonotes}

\icmltitlerunning{Anticipating Domain Shifts via Geometry-Guided Functional Probing}

\begin{document}

\twocolumn[
  \icmltitle{Anticipating Domain Shifts via Geometry-Guided Functional Probing}



  \icmlsetsymbol{equal}{*}

  \begin{icmlauthorlist}
    \icmlauthor{Meng Cao}{hau,nuaa,miit}
    \icmlauthor{Jiexi Liu}{nufe}
    \icmlauthor{Songcan Chen}{nuaa,miit}
  \end{icmlauthorlist}

  \icmlaffiliation{hau}{Faculty of Computer and Software Engineering, Huai'an University, Huai'an, China}
  \icmlaffiliation{nufe}{SSchool of Computer and Artificial Intelligence, Nanjing University of Finance and Economics, Nanjing, China}
  \icmlaffiliation{nuaa}{College of Computer Science and Technology, Nanjing University of Aeronautics and Astronautics, Nanjing, China}
  \icmlaffiliation{miit}{MIIT Key Laboratory of Pattern Analysis and Machine Intelligence, Nanjing University of Aeronautics and Astronautics, Nanjing, China}

  \icmlcorrespondingauthor{Songcan Chen}{s.chen@nuaa.edu.cn}

  \icmlkeywords{Machine Learning, ICML}

  \vskip 0.3in
]



\printAffiliationsAndNotice{}  

\begin{abstract}
Domain generalization (DG) aims to learn a model from multiple source domains that remains reliable on unseen target domains.
Recent studies have sought flat minima in the loss landscape to enhance robustness to diverse input variations, thereby mitigating domain shift in classification tasks.
However, many existing methods rely on generic parameter-space perturbations that are not explicitly guided by the geometry of class decision boundaries and often incur additional computational costs when searching for perturbations.
This motivates us to leverage the learned geometry of the classifier's decision boundary to randomly construct diverse predictive variations in anticipation of unseen domain shifts.
To this end, we propose Anticipating Shifts via Functional Probing (\ours), a framework that promotes local flatness along the explored functional directions by jointly optimizing a family of perturbed predictive functions.
Specifically, \ours{} constructs perturbation directions that evolve with the classifier by randomly combining pairwise differences between its class-weight vectors, enabling structured functional exploration without costly perturbation search.
\textit{Theoretically}, with the SmoothMax objective, we characterize the induced curvature and sensitivity regularization and establish a local bound on loss increases that depends on how well the functional probes cover shift-induced predictive variations.
\textit{Empirically}, we demonstrate through extensive experiments on five benchmarks that \ours{} consistently outperforms strong baselines while maintaining low training overhead.
\end{abstract}

\section{Introduction} \label{sec:intro}

Conventional machine learning typically assumes that training and test data are drawn from the same distribution \cite{vapnik1998statistical}, following the independent and identically distributed (i.i.d.) assumption.
However, this assumption is often violated in real-world applications, where distribution shifts can substantially degrade predictive performance \cite{shi2022gradient}.
To address this challenge, domain generalization (DG) \cite{eastwood2022probable} aims to induce a model from multiple source domains that generalizes reliably to unseen target domains.

\begin{figure*}[t]
	\centering
	\includegraphics[width=0.9\textwidth]{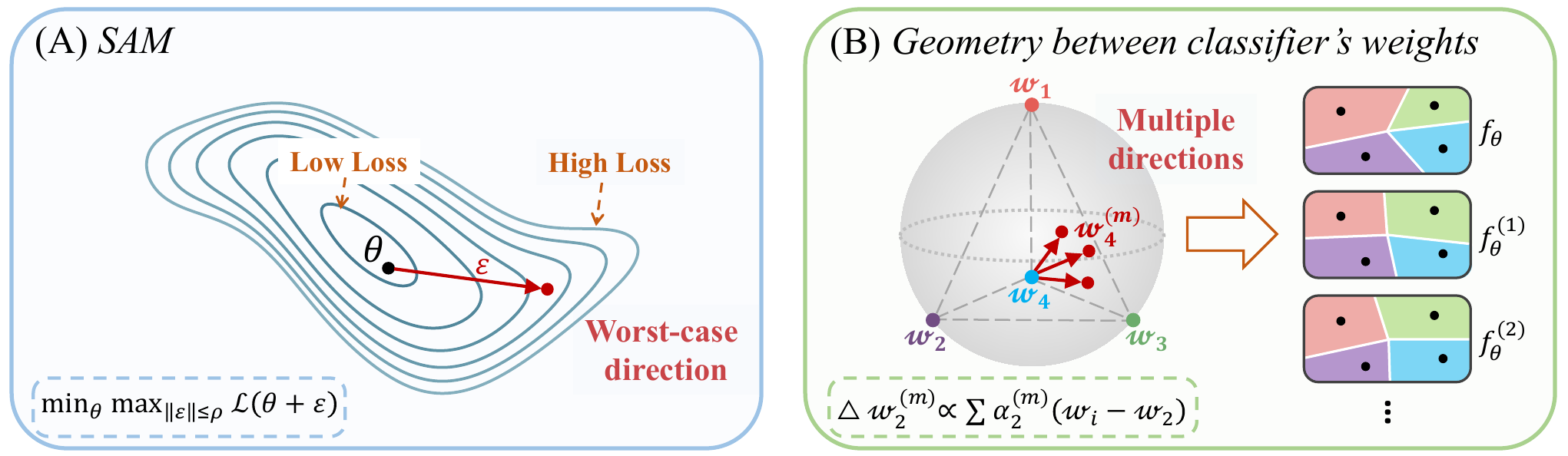}
	\caption{Comparison of perturbation strategies. (A) SAM searches for a worst-case perturbation within a bounded parameter neighborhood. (B) Multiple geometry-guided perturbation directions (red arrows \textcolor{red}{$\to$}) are constructed from pairwise classifier weight differences (gray dashed lines \textcolor{gray}{\customdashed}), yielding diverse predictive functions without gradient-based perturbation search. Notably, the sphere in (B) is purely illustrative and does not imply the need for spherical constraints.}
	\label{fig:ours:intro}
\end{figure*}

A wide range of methods have been proposed to improve DG, including invariant representation learning \cite{zhou2025learning}, data augmentation \cite{zhou2024mixstyle}, and meta-learning \cite{li2018learning}.
Beyond these paradigms, recent studies have demonstrated the efficacy of pursuing flat minima, where the loss landscape remains relatively insensitive to local parameter perturbations, to mitigate domain shift in the classification tasks. 
SWAD \cite{cha2021swad} achieves flatter solutions through weight averaging, while MeCAM \cite{chen2024meta} introduces curvature-aware optimization to guide convergence toward flatter solutions.
Building upon sharpness-aware minimization \cite{foret2021sharpnessaware}, SAGM \cite{wang2023sharpness} jointly minimizes empirical risk, perturbed loss, and their gap through implicit gradient matching.
SFT \cite{li2025seeking} pursues consistent flat minima across source domains by refining their loss landscapes.
CGM \cite{choi2026beyond} promotes domain-wise flatness while mitigating sharpness imbalance across source domains.
Beyond cross-domain discrepancies in flatness, the anisotropic nature of loss landscapes poses another challenge, as solutions that are flat along certain directions may remain sharp along others.
To address this issue, DA-SAM \cite{he2026navigating} incorporates domain-adaptive perturbations and multi-directional exploration to account for both domain heterogeneity and anisotropic sharpness.
Despite their methodological differences, these perturbation-based methods typically explore flatness through gradient-based perturbation search, incurring additional training overhead.
Moreover, as illustrated in Fig.~\ref{fig:ours:intro}, their perturbation neighborhoods are primarily defined using generic parameter-space metrics, without explicitly exploiting the classifier's learned structure of the decision boundary.
Consequently, the resulting perturbation exploration may be less targeted toward variations that affect classification decisions.

These aforementioned limitations highlight the requirement for a computationally efficient and decision-aware strategy for exploring diverse perturbation directions.
Intuitively, in classification, even label-preserving domain shifts can alter the relative predictive scores of competing classes, thereby compromising prediction reliability.
Crucially, the sensitivity of these scores to representation variations is governed by the classifier's learned inter-class weight geometry \cite{papyan2020prevalence}.
Inspired by this insight, we exploit the classifier's inter-class geometry to construct diverse functional perturbations that probe potential changes in class-relative scores.
These perturbations evolve with the classifier, enabling us to anticipate diverse predictive variations under unseen domain shifts without costly gradient-based perturbation search.
To this end, we propose Anticipating Shifts via Functional Probing (\ours), a framework that promotes local flatness along the explored functional directions by jointly optimizing a family of perturbed predictive functions.
Specifically, \ours{} generates classifier-adaptive perturbation directions by combining pairwise differences between classifier weight vectors using random coefficients, allowing these directions to evolve with the classifier during training.
The resulting perturbed functions share the same backbone and are jointly optimized using a temperature-controlled SmoothMax objective \cite{li2023tilted}, which emphasizes high-loss functional variations.
Moreover, we theoretically demonstrate that our \ours{} induces curvature and sensitivity regularization and derive a local upper bound on loss increases that depends on how well the functional probes cover shift-induced predictive variations.
In summary, our main contributions can be highlighted as follows:
\begin{itemize}
	\item We propose a framework, namely Anticipating Shifts via Functional Probing (\ours), to promote local flatness along the explored diverse functional directions.
	\item We employ the SmoothMax objective to jointly optimize a family of predictive functions perturbed along directions that evolve with the classifier through random combinations of pairwise weight differences.
	\item We theoretically demonstrate the induced curvature and sensitivity regularization locally bounds loss increases that depends on how well the functional probes cover shift-induced predictive variations.
  \item We empirically demonstrate through extensive experiments on five benchmarks that \ours{} consistently outperforms strong baselines with low training overhead.
\end{itemize}

\section{Methodology} \label{sec:method}

In this section, a more detailed discussion is presented, including theoretical interpretation and practical methodology.

\subsection{Problem Setup and Overview}

DG aims to generalize from $N$ source domains to target domains.
The $d$-th source domain provides $\mathcal{D}_{\mathcal{S}}^{d} =\{(\bm{x}_i^{d},y_i^{d})\}_{i=1}^{N_d}$, sampled from a joint distribution $P_{\mathcal S}^{d}(\bm{X},Y)$ \cite{zhou2023domain}.
The target distribution $P_{\mathcal{T}}(\bm{X},Y)$ is unavailable during training, and all domains share the label space $\mathcal{Y}=\{1, \ldots, C\}$.
We consider a standard classification network $f_{\theta}$, e.g., ResNet-50 \cite{he2016deep}, which consists of a feature extractor $h_{\phi}: \mathcal{X} \to \mathbb{R}^{r}$ and an affine classification head $g_{\omega}: \mathbb{R}^{r} \to \mathbb{R}^{C}$.
Thus, we have
\begin{equation*}
	f_{\theta}(\bm{x}) = g_{\omega}(h_{\phi}(\bm{x})), \hspace{0.25em} \bm{z} = h_{\phi}(\bm{x}), \hspace{0.25em} \textnormal{and} \hspace{0.5em} g_{\omega}(\bm{z}) = \bm{W}\bm{z} + \bm{b},
\end{equation*}
where $\bm{W}=[\bm{w_1}, \ldots, \bm{w_K}]^\top \in \mathbb{R}^{K \times r}$, $\omega = (\bm{W},\bm{b})$, and $\theta = (\phi, \omega)$.

\begin{figure*}[t]
	\centering
	\includegraphics[width=\textwidth]{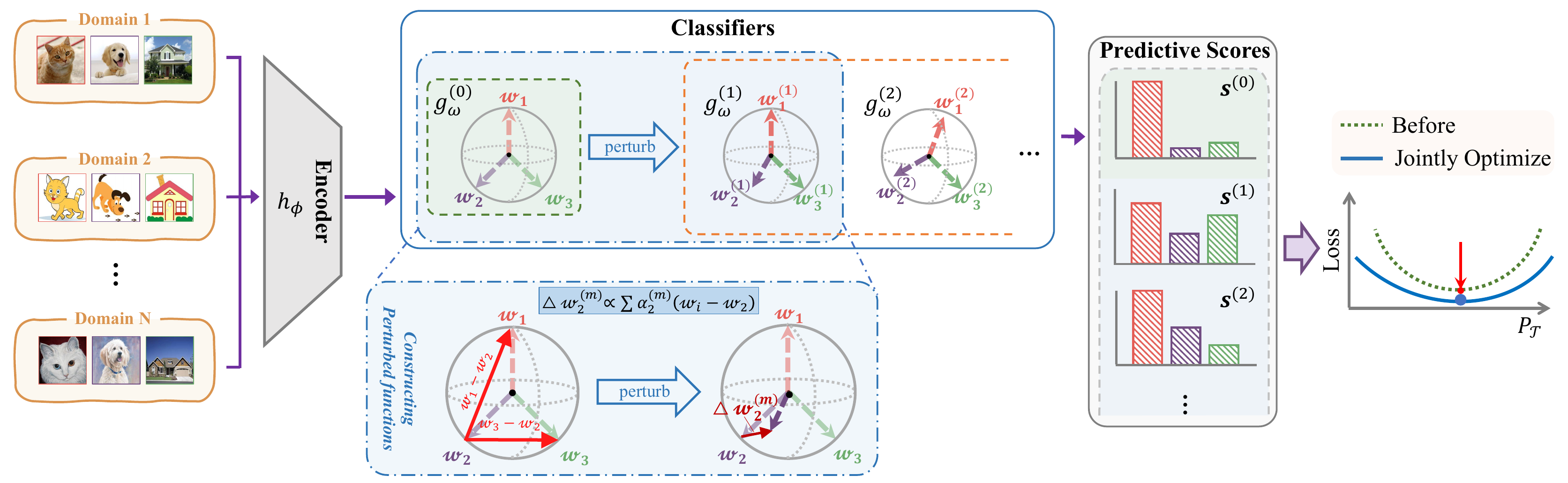}
	\caption{The framework of the proposed \ours. Compared with the standard network $g_{\omega}^{(0)} \circ h_{\phi}$, \ours{} additionally constructs a family of perturbed predictive functions guided by the classifier's weight geometry, as illustrated by the blue dashed box, and jointly optimizes them through the corresponding predictive scores $\bm{s}^{(m)}$. In this way, \ours{} promotes local functional flatness along the explored perturbation directions, without requiring gradient-based perturbation search.}
	\label{fig:ours:framework}
\end{figure*}

Since unseen domains may induce diverse changes in predictive behavior \cite{cao2025simple}, relying on a single source-induced predictor provides only a limited view of such variations.
To broaden the predictive variations explored during training, our proposed \ours{} augments the original classifier $g_{\omega}$ with multiple perturbed heads, forming a family of neighboring predictive functions that can facilitate generalization to unseen domains.

\subsection{\ours}

As illustrated in Fig. \ref{fig:ours:framework}, our proposed \ours{} framework consists of two stages: 1) constructing perturbed functions from pairwise class-weight contrasts, and 2) jointly optimizing these functions with low training overhead.

\paragraph{Constructing perturbed functions from pairwise class-weight contrasts.}
In multi-class classification, determining whether a sample belongs to class $c$ generally requires comparing its predictive score for class $c$ with those for all remaining classes.
Given the original classifier output $\bm{s}^{(0)} = g_{\omega}(\bm{z})$, where $g_{\omega}$ appears as $g_{\omega}^{(0)}$ in Fig. \ref{fig:ours:framework}, the relative score between classes $j$ and $c$ can be expressed as
\begin{equation*}
	s_j^{(0)} - s_c^{(0)} = (\bm{w}_j-\bm{w}_c)^{\top} \bm{z} + (b_j - b_c),
\end{equation*}
where $s_j^{(0)}$ and $s_c^{(0)}$ denote the corresponding entries of $\bm{s}^{(0)}$.
Thus, the pairwise difference $\bm{w}_j-\bm{w}_c$ directly governs how the relative score between classes $j$ and $c$ responds to variations in the representation.
Accordingly, for each class $c$, we collect its pairwise class-weight contrasts as
\begin{equation} \label{eq:ours:pairwise_matrix}
	\mathcal{G}_c = [\bm{w}_j-\bm{w}_c]_{j \ne c} \in \mathbb{R}^{r \times (C-1)}.
\end{equation}

Subsequently, we utilize $\mathcal{G}c$ to transform simple random coefficients into class-conditioned perturbation directions.
For each perturbed head $m \in \{1, \ldots, M\}$ and class $c$, we sample a random coefficient vector $\bm{\alpha}_c^{(m)}=(\alpha_{c,j}^{(m)})_{j\neq c}$ at initialization, normalize it to satisfy $\|\bm{\alpha}_c^{(m)}\|_2=1$, and keep it fixed throughout training.
In this way, the corresponding geometry-guided perturbation can be constructed as
\begin{gather}
  \bm{n}_c^{(m)} = \mathcal{G}_c\bm{\alpha}_c^{(m)}, \label{eq:ours:weight_perturbation} \\
  \Delta\bm{w}_c^{(m)} = \gamma\|\bm{w}_c\|_2\, \frac{\bm{n}_c^{(m)}}{\|\bm{n}_c^{(m)}\|_2}, \label{eq:ours:delta:w}
\end{gather}
where $\gamma > 0$ controls the relative perturbation magnitude.
Intuitively, Eq. \eqref{eq:ours:delta:w} scales the geometry-guided direction obtained from Eq. \eqref{eq:ours:weight_perturbation}, where normalization isolates the direction from its magnitude, and $\|\bm{w}_c\|_2$ ensures a consistent relative perturbation strength across classes.
Notably, although $\bm{\alpha}_c^{(m)}$ remains fixed, both $\mathcal{G}_c$ and $\|\bm{w}_c\|_2$ evolve during training, allowing the perturbations to adapt to the learned classifier geometry and reflect the evolving discriminative relationships between classes.

Stacking these class-wise perturbations yields $\Delta\bm{W}^{(m)}$, giving the $m$-th perturbed head as
\begin{equation} \label{eq:ours:perturbed_head}
  g_{\omega}^{(m)}(\bm{z}) = (\bm{W} + \Delta\bm{W}^{(m)})\bm{z} + \bm{b} = \bm{s}^{(0)} + \bm{e}^{(m)}(\bm{z}),
\end{equation}
where $\bm{e}^{(m)}(\bm{z})=\Delta\bm{W}^{(m)}\bm{z}$ and all heads share the bias $\bm{b}$.

The following lemma explicitly characterizes the structure of the induced functional variations.
To this end, we define the class-contrast subspace as follows:
\begin{equation} \label{eq:ours:contrast_subspace}
  \mathcal{S}(\bm{W}) = \operatorname{span} \{\bm{w}_j-\bm{w}_c : j,c \in \mathcal{Y}\},
\end{equation}
and let $\bm\Pi_{\mathcal S}$ denote the corresponding orthogonal projector.

\begin{lemma}[Geometry of the Induced Predictive Variations] \label{lem:ours:geometry}
	For every perturbed head constructed by Eq. \eqref{eq:ours:weight_perturbation}, there exists $\bm{A}^{(m)}\in \mathbb{R}^{C \times C}$ such that
	\begin{equation*} \label{eq:ours:score_recombination}
		\bm{A}^{(m)}\bm{1} = \bm{0}, \hspace{0.25em}
		\Delta\bm{W}^{(m)} = \bm{A}^{(m)}\bm{W}, \hspace{0.25em}
  		\bm{e}^{(m)}(\bm{z}) = \bm{A}^{(m)}(\bm{s}^{(0)} - \bm{b}).
	\end{equation*}
	Furthermore,
	\begin{equation*} \label{eq:ours:geometry_bound}
  		\bm{e}^{(m)}(\bm{z}) = \bm{e}^{(m)}(\bm{\Pi}_{\mathcal{S}} \bm{z}), \hspace{0.65em}
  		\| \bm{e}^{(m)}(\bm{z}) \|_2 \leq \gamma \| \bm{W} \|_F\| \bm{\Pi}_{\mathcal{S}}\bm{z} \|_2.
  	\end{equation*}  	
  	In particular, for any $\delta\bm{z}\in\mathcal{S}(\bm{W})^\perp$,
  	\begin{gather*}
  		\operatorname{Softmax}\!\left(g_{\omega}^{(0)}(\bm{z}+\delta\bm{z})\right) = \operatorname{Softmax}\!\left(g_{\omega}^{(0)}(\bm{z})\right), \\
      \bm{e}^{(m)}(\bm{z}+\delta\bm{z}) = \bm{e}^{(m)}(\bm{z}).
  	\end{gather*}
\end{lemma}
Accordingly, the induced perturbations can be viewed as linear recombinations of the feature-dependent class scores and depend only on the representation components involved in pairwise discrimination.
Variations along $\mathcal{S}(\bm{W})^\perp$ shift all class logits equally and therefore leave the softmax prediction unchanged.
Hence, the proposed perturbations naturally focus on classifier-relevant variations that can alter relative class score, rather than arbitrary changes in the representation space. This provides an explicit structural characterization of the explored functions without assuming domain-invariant directions.
The corresponding proofs have been provided in Appendix \ref{sub:apx:theory:lemma1}.

\paragraph{Jointly optimizing the function family.}
Uniformly averaging the losses of all heads $\{g_{\omega}^{(m)}\}_{m=0}^{M}$ may be suboptimal, since different perturbed functions can exhibit varying degrees of prediction risk.
We therefore adopt a temperature-controlled SmoothMax objective \cite{li2023tilted} as
\begin{equation} \label{eq:ours:loss}
  \resizebox{\linewidth}{!}{
	$\mathcal{L} = \frac{1}{B}\sum_{i=1}^{B} \mathcal{L}_i =  \frac{1}{B}\sum_{i=1}^{B} \tau \log \left[\frac{1}{M+1} \sum_{m=0}^{M} \exp\left(\frac{\ell(\bm{s}_i^{(m)}, y_i)}{\tau}\right) \right],$}
\end{equation}
where $B$ denotes the batch size, $\ell(\cdot, \cdot)$ denotes the cross-entropy loss \cite{vapnik1998statistical}, and $\tau > 0$ denotes the temperature controlling the degree of emphasis on high-loss functions.
In this way, its sensitivity to to each constituent loss can be formulated as
\begin{equation} \label{eq:ours:loss:gardient}
  p_i^{(m)} = \frac{\partial\mathcal L_i}{\partial\ell(\bm s_i^{(m)},y_i)} = \frac{\exp(\ell(\bm s_i^{(m)},y_i)/\tau)}   {\sum_{k=0}^M\exp(\ell(\bm s_i^{(k)},y_i)/\tau)}.
\end{equation}
Therefore, compared with uniform averaging, Eq. \eqref{eq:ours:loss} implicitly assigns greater emphasis to the high-loss functional variations specific to each example, allowing the optimization to focus more on locally challenging perturbations.
As discussed in Appendix \ref{sec:apx:variational}, this objective admits an equivalent variational interpretation as an importance-weighted loss regularized by a KL divergence from the uniform prior, eliminating the need for hand-crafted head-wise weights.

It is worth noting that, during training, all heads reuse the same backbone representations, while their perturbations are computed algebraically from the current classification weights.
As a result, no additional gradient-ascent search is required for perturbation construction, resulting in low training overhead.
Detailed algorithm is provided in Algo.~\ref{algo:ours}.

\begin{algorithm}[t]
	\caption{\ours}
	\label{algo:ours}
	
	\textbf{Input:} Training set, batch size $B$, number of source domains $N$, number of class $C$, number of perturbed classifiers $M$, maximum iteration $T$, the temperature $\tau$, and the perturbation magnitude $\gamma$
	
	\textbf{Parameters:} An encoder $h_{\phi}$, and the classifier $g_{\omega}^{(0)}$
	
	\textbf{Output:} Encoder $h_{\phi}$, and the classifiers $\{g_{\omega}^{(m)}\}_{m=0}^{M}$
	
	\begin{algorithmic}[1]
		\STATE Randomly generate the normalized perturbed coefficients $\{\bm{\alpha}_{c}^{(m)}\}_{m=1}^{M}$
		\FOR{$t \leftarrow 1$ to $T$}
		\STATE Randomly sample a batch $S = \left\{\left(\bm{x}_b, y_b\right)\right\}_{b=1}^{B}$
		\\ \textcolor{blue}{\textit{\# Extract the latent representation}}
		\STATE $\bm{z} \leftarrow h\left(\bm{x}\right)$
		\\ \textcolor{blue}{\textit{\# Reconstruct the perturbed classifiers}}
		\STATE $\mathcal{G}_c \leftarrow$ Eq. \eqref{eq:ours:pairwise_matrix} with $g_{\omega}^{(0)}$
		\STATE $\Delta{\bm{\omega}}_{c}^{(m)} \leftarrow$ Eq. \eqref{eq:ours:delta:w} with $\mathcal{G}_c$ and $\bm{\alpha}_c^{(m)}$
		\\ \textcolor{blue}{\textit{\# Achieve $m$-th predictive score}}
		\STATE $\bm{s}^{(m)} \leftarrow$ Eq. \eqref{eq:ours:perturbed_head} with $\bm{z}$, $g_{\omega}^{(0)}$ and $\Delta{\bm{W}}^{(m)}$
		\\ \textcolor{blue}{\textit{\# Overall Objective Function}}
		\STATE $\mathcal{L} \leftarrow$ Eq. \eqref{eq:ours:loss} with $\{\bm{s}^{(m)}\}_{m=0}^{M}$
		\STATE Update network parameters
		\ENDFOR
	\end{algorithmic}
\end{algorithm}

\subsection{Theoretical Interpretation}

We next provide two complementary theoretical interpretations of our \ours, including coverage-dependent loss control under unseen domain shifts and local implicit regularization induced by the SmoothMax objective.

For analysis, consider a source example $(\bm{x}_i,y_i)$ and its label-preserving counterpart $T_{\mathcal T}(\bm{x}_i)$ under an unseen target domain.
For brevity, let $\bm{s} = f_\theta(\bm{x}_i)$ and $y = y_i$.
The target-induced predictive deviation can be then expressed as
\begin{equation} \label{eq:ours:target_deviation}
	\bm{e}_{\mathcal T} = f_\theta(T_{\mathcal T}(\bm{x}_i)) - f_\theta(\bm{x}_i).
\end{equation}
Using the explored perturbations $\{\bm{e}^{(m)}\}_{m=0}^{M}$, with $\bm{e}^{(0)}=\bm{0}$, we can decompose this deviation as
\begin{equation} \label{eq:ours:coverage_decomposition}
	\bm{e}_{\mathcal T} = \sum_{m=0}^{M}q_m\bm{e}^{(m)}+\bm{v}, \quad q_m \geq 0,\quad \sum_{m=0}^{M}q_m=1.
\end{equation}
Here, $q_m$ characterizes the contribution of each explored variation, while $\bm{v}$ represents the residual component not captured by their convex combination.
Accordingly, a smaller $\|\bm{v}\|_2$ indicates better coverage of the target-induced deviation by the explored functional variations.
Let $\mathcal{Q}_M$ denote the probability simplex over the $M + 1$ heads and let $\pi_m = 1 / (M + 1)$ denote the uniform head weights.
\begin{proposition}[Loss Control under Incomplete Coverage] \label{prop:robustness}
	For the cross-entropy loss and the decomposition in Eq. \eqref{eq:ours:coverage_decomposition}, the following holds for any $\bm{q}\in\mathcal Q_M$ and $\tau>0$:
	\begin{equation} \label{eq:ours:robustness}
		\ell(\bm{s}+\bm{e}_{\mathcal{T}}, y) \leq \mathcal{L}_i + \underbrace{\tau \operatorname{KL}(\bm{q}\|\bm{\pi})}_{\textnormal{weighting discrepancy}} + \underbrace{\sqrt{2} \|\bm{v}\|_2}_{\textnormal{uncovered deviation}}.
	\end{equation}
	With the convex hull $\mathcal{C}_i = \left\{\sum_{m=0}^{M}q_m\bm{e}^{(m)}: \bm{q} \in \mathcal{Q}_{M} \right\}$, minimizing the residual over $\bm{q}$ then yields
	\begin{equation} \label{eq:ours:hull_bound}
    	\ell(\bm{s} + \bm{e}_{\mathcal{T}}, y) \leq \mathcal{L}_i + \tau \log(M + 1) + \sqrt{2}\operatorname{dist}(\bm{e}_{\mathcal{T}}, \mathcal{C}_i).
	\end{equation}
\end{proposition}

Prop. \ref{prop:robustness} establishes a coverage-dependent loss bound in Eq. \eqref{eq:ours:hull_bound}, where the target loss is controlled by the training objective, a constant term, and the distance from the target-induced deviation to the convex hull of the explored variations.
A smaller distance tightens the bound, highlighting the importance of covering predictive variations induced by unseen domain shifts.
Together with the SmoothMax loss in Eq. \eqref{eq:ours:loss}, this proposition explains how geometry-guided functional probing ($\Delta\bm{W}^{(m)}$) facilitates generalization by providing explicit loss control when the explored functional variations adequately cover these predictive changes.

\begin{proposition}[Local Implicit Regularization] \label{prop:ours:local}
	Fix $\bm{s}$ and $y$, and suppose the loss has a locally Lipschitz Hessian in a neighborhood of $\bm s$.
	Let $\bm{e}^{(0)} = \bm{0}$ and $\max_m\|\bm{e}^{(m)}\|_2 \leq \varepsilon$.
	For $m$ uniformly distributed over $\{0, \ldots, M\}$, we define
	\begin{equation*}
		\bar{\bm{s}} = \bm{s} + \mathbb{E}_m[\bm{e}^{(m)}], \quad \bm{\Sigma}_e = \operatorname{Cov}_m(\bm{e}^{(m)}).
	\end{equation*}
	Let $\bm{g} = \nabla_{\bm{s}}\ell(\bm{s}, y)$ and $\bm{H} = \nabla_{\bm{s}}^2\ell(\bm{s}, y)$.
	For fixed $\tau > 0$, as $\varepsilon \to 0$, the SmoothMax objective satisfies:
	\begin{equation*} \label{eq:ours:taylor}
		\mathcal{L}_i = \ell(\bar{\bm{s}}, y) + \underbrace{\frac{1}{2}\Tr(\bm{H}\bm{\Sigma}_e)}_{\textnormal{curvature term}} + \underbrace{\frac{1}{2\tau}\bm{g}^\top\bm{\Sigma}_e\bm{g}}_{\textnormal{sensitivity term}} + \mathcal{O}(\varepsilon^3).
	\end{equation*}
\end{proposition}

Prop. \ref{prop:ours:local} reveals that, locally, our objective can be interpreted as the loss augmented with curvature- and sensitivity-dependent regularization along the perturbation geometry characterized by $\bm{\Sigma}_e$.
These regularization effects encourage lower loss curvature and sensitivity along the explored functional directions, thereby promoting local functional flatness.
As characterized in Lemma \ref{lem:ours:geometry}, these directions are guided by the classifier geometry associated with pairwise discrimination.
This expansion provides a local interpretation, while the original SmoothMax objective directly governs optimization at finite perturbation scales.

Their corresponding proofs are provided in Appendix \ref{subsec:apx:prop1} and \ref{sub:apx:theory:local}, respectively.

\section{Experiments} \label{sec:exp}

In this section, extensive experiments have been constructed to comprehensively evaluate the effectiveness of \ours {} on both toy data and five standard Benchmarks.

\begin{figure*}[t]
	\centering
	\includegraphics[width=\linewidth]{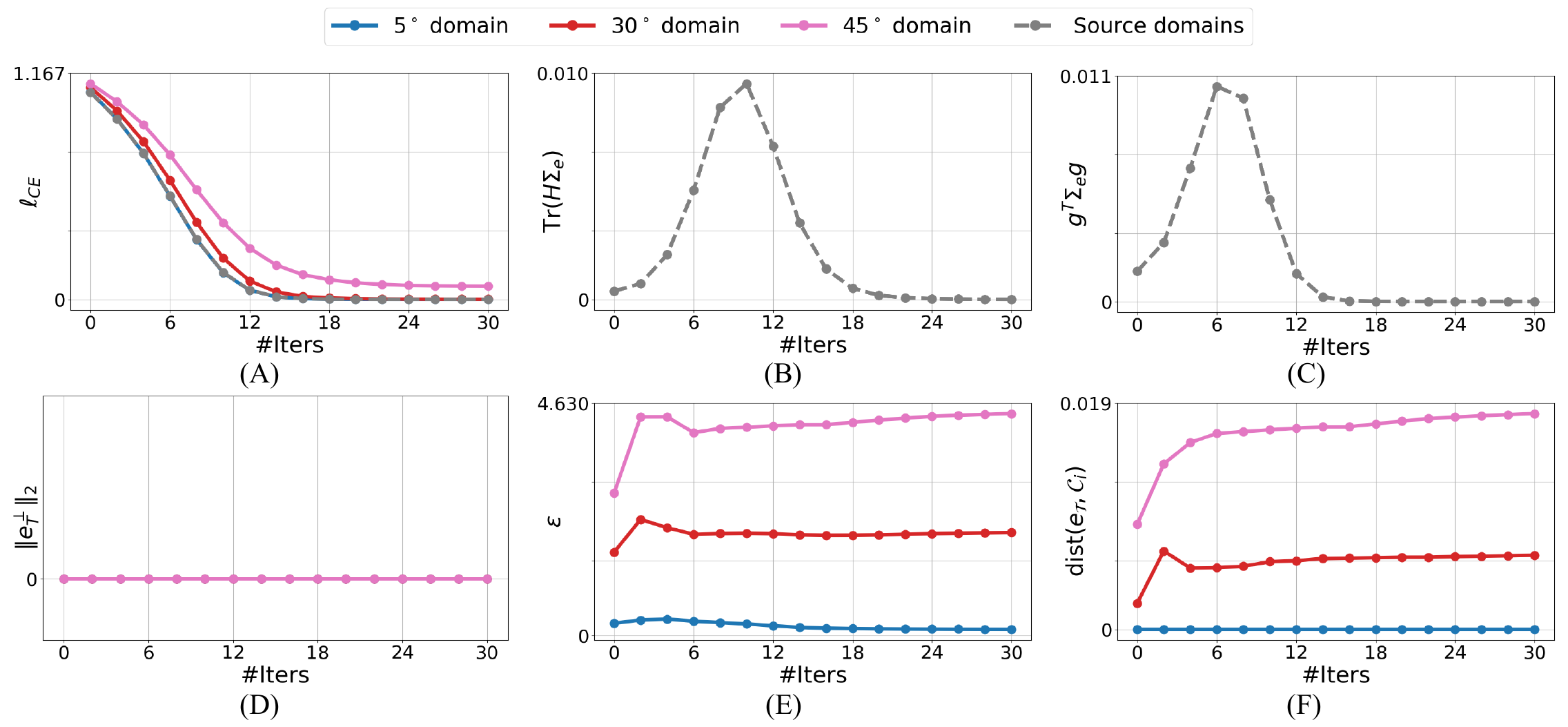}
	\caption{Toy illustration of the functional perturbation geometry under rotated domain shifts, which consists of (A) the classification loss, (B) the curvature regularization term, (C) the sensitivity regularization term, (D) the norm of target orthogonal residual, (E) the magnitude of target variation, and (F) the distance to the finite perturbation hull throughout training.}
	\label{fig:ours:toy}
\end{figure*}

\begin{table*}[t]
	\centering
	\caption{Overall accuracy results on five Benchmarks. The \textbf{bold} and \underline{underline} items are the best and the second-best results, respectively. $\dagger$ denotes results reproduced by us, while $\ddagger$ denotes results reported in \cite{he2026navigating}.}
	\label{tab:result_avg}
	\begin{tabular}{l cccccc}
		\toprule
		Methods & VLCS  & PACS & OfficeHome & TerraIncognita & DomainNet & Avg \\
		\midrule
		ERM \citeay{vapnik1998statistical}{1998}          & 77.5 $\pm$ 0.4            & 85.5 $\pm$ 0.2            & 66.5 $\pm$ 0.3            & 46.1 $\pm$ 1.8            & 40.9 $\pm$ 0.3            & 63.3                      \\
		Mixup \citeay{yan2020improve}{2020}               & 77.4 $\pm$ 0.6            & 84.6 $\pm$ 0.6            & 68.1 $\pm$ 0.3            & 47.9 $\pm$ 0.8            & 39.2 $\pm$ 0.4            & 63.4                      \\
		DANN \citeay{ganin2016domain}{2016}               & 78.6 $\pm$ 0.7            & 83.6 $\pm$ 1.1            & 65.9 $\pm$ 0.6            & 46.7 $\pm$ 1.6            & 38.3 $\pm$ 0.3            & 62.6                      \\
		MLDG \citeay{li2018learning}{2018}                & 77.2 $\pm$ 0.4            & 84.9 $\pm$ 1.0            & 66.8 $\pm$ 0.6            & 47.7 $\pm$ 0.9            & 41.2 $\pm$ 0.3            & 63.6                      \\
		GroupDRO \citeay{sagawa2020distributionally}{2020}& 76.7 $\pm$ 0.6            & 84.4 $\pm$ 0.8            & 66.0 $\pm$ 0.7            & 43.2 $\pm$ 1.1            & 33.3 $\pm$ 0.2            & 60.7                      \\
		IRM \citeay{arjovsky2019invariant}{2019}          & 78.5 $\pm$ 0.5            & 83.5 $\pm$ 0.8            & 64.3 $\pm$ 2.2            & 47.6 $\pm$ 0.8            & 33.9 $\pm$ 1.9            & 61.6                      \\
		VREx \citeay{krueger2021out}{2021}                & 78.3 $\pm$ 0.2            & 84.9 $\pm$ 0.6            & 66.4 $\pm$ 0.6            & 46.4 $\pm$ 0.6            & 33.6 $\pm$ 3.0            & 61.9                      \\
		EQRM \citeay{eastwood2022probable}{2022}          & 77.8 $\pm$ 0.6            & 86.5 $\pm$ 0.2            & 67.5 $\pm$ 0.3            & 47.8 $\pm$ 0.6            & 41.0 $\pm$ 0.6            & 64.1                      \\
		Fish \citeay{shi2022gradient}{2022}               & 77.8 $\pm$ 0.3            & 85.5 $\pm$ 0.3            & 68.6 $\pm$ 0.4            & 45.1 $\pm$ 1.3            & 42.7 $\pm$ 0.2            & 63.9                      \\
		Fishr \citeay{rame2022fishr}{2022}                & 77.8 $\pm$ 0.1            & 85.5 $\pm$ 0.4            & 67.8 $\pm$ 0.1            & 47.4 $\pm$ 1.6            & 41.7 $\pm$ 0.3            & 64.0                      \\
		CORAL \citeay{sun2016deep}{2016}                  & 78.8 $\pm$ 0.6            & 86.2 $\pm$ 0.3            & 68.7 $\pm$ 0.3            & 47.6 $\pm$ 1.0            & 41.5 $\pm$ 0.2            & 64.6                      \\
		MMD \citeay{li2018domain}{2018}                   & 77.5 $\pm$ 0.9            & 84.6 $\pm$ 0.5            & 66.3 $\pm$ 0.1            & 42.2 $\pm$ 1.6            & 23.4 $\pm$ 9.5            & 58.8                      \\
		Mixstyle \citeay{zhou2024mixstyle}{2024}          & 77.6 $\pm$ 0.9            & 85.2 $\pm$ 1.1            & 60.4 $\pm$ 0.5            & 44.0 $\pm$ 1.3            & 34.0 $\pm$ 0.3            & 60.2                      \\
		RDM \citeay{nguyen2023domain}{2024}               & 78.4 $\pm$ 0.4            & 87.2 $\pm$ 0.7            & 67.3 $\pm$ 0.4            & 47.5 $\pm$ 1.0            & 43.4 $\pm$ 0.4            & 64.8                      \\
		TCRI$\dagger$ \citeay{salaudeen2024causally}{2024}& 79.9 $\pm$ 0.6            & 87.0 $\pm$ 0.5            & 67.9 $\pm$ 0.4            & \underline{51.2 $\pm$ 0.8}& 42.0 $\pm$ 0.1            & 65.6                      \\
		I$^3$C \citeay{zhou2025learning}{2025}            & 79.6 $\pm$ 0.9            & 87.1 $\pm$ 0.9            & \underline{70.2 $\pm$ 0.5}& 49.6 $\pm$ 1.9            & 42.6 $\pm$ 0.6            & 65.8                      \\
		GGA \citeay{ballas2025gradient}{2025}             & 79.9 $\pm$ 0.4            & 87.3 $\pm$ 0.4            & 68.5 $\pm$ 0.2            & 50.6 $\pm$ 0.1            & \underline{45.2 $\pm$ 0.2}& 66.3                      \\
		\midrule
		SAGM$\ddagger$ \citeay{wang2023sharpness}{2023}   & 79.1 $\pm$ 1.0            & 86.9 $\pm$ 0.3            & 69.4 $\pm$ 0.1            & 48.6 $\pm$ 1.5            & 44.7 $\pm$ 0.2            & 65.7                      \\
		CRSAM$\ddagger$ \citeay{wu2024cr}{2024}           & 79.1 $\pm$ 0.6            & 85.4 $\pm$ 0.7            & 68.9 $\pm$ 1.0            & 45.3 $\pm$ 0.4            & 44.3 $\pm$ 0.1            & 64.6                      \\
		FSAM$\ddagger$ \citeay{li2024friendly}{2024}      & 79.4 $\pm$ 0.1            & 86.5 $\pm$ 0.3            & \underline{70.2 $\pm$ 0.1}& 46.1 $\pm$ 0.6            & 44.9 $\pm$ 0.1            & 65.4                      \\
		DA-SAM \citeay{he2026navigating}{2026}            & 79.6 $\pm$ 0.8            & \underline{87.5 $\pm$ 0.4}& 68.4 $\pm$ 0.3            & 50.0 $\pm$ 0.2            & 44.5 $\pm$ 0.2            & 66.0                      \\
		CGM \citeay{choi2026beyond}{2026}                 & \underline{80.1 $\pm$ 0.1}& \underline{87.5 $\pm$ 0.5}& \textbf{70.5 $\pm$ 0.1}   & 48.3 $\pm$ 0.9            & \textbf{45.6 $\pm$ 0.0}   & \underline{66.4}          \\
		\midrule
		\ours~(\textit{ours})                             & \textbf{80.4 $\pm$ 0.0}   & \textbf{88.3 $\pm$ 0.4}   & 69.8 $\pm$ 0.1            & \textbf{53.6 $\pm$ 0.7}   & 44.3 $\pm$ 0.1            & \textbf{67.3}             \\
		\bottomrule
	\end{tabular}
\end{table*}

\begin{table*}[h!]
	\centering
	\caption{Ablation study across five benchmarks. \textbf{Isotropic} uses random perturbation directions and \textbf{Shuffle} randomly shuffles the geometry-guided directions across classes. \textbf{Ave. Loss} and \textbf{Max Loss} replace SmoothMax with the average and maximum losses across all heads during training. \textbf{Only $g_{\omega}^{(0)}$} and \textbf{Top-$K$} perform inference using only the reference head and the $K$ most confident heads.}
	\label{tab:ours:ablation}
	\begin{tabular}{l|l | ccccc}
		\toprule
		\multicolumn{2}{c|}{}& VLCS  & PACS & OfficeHome & TerraIncognita & DomainNet \\
		\midrule
		\multicolumn{2}{c|}{Baseline} & 77.5 $\pm$ 0.4 & 85.5 $\pm$ 0.2 & 66.5 $\pm$ 0.3 & 46.1 $\pm$ 1.8 & 40.9 $\pm$ 0.3 \\
		\midrule
		\multirow{4}{*}{Training} & Isotropic & 78.9 $\pm$ 0.2 & 87.3 $\pm$ 0.2 & 67.3 $\pm$ 0.1 & 49.2 $\pm$ 1.7 & 42.6 $\pm$ 0.5 \\
		& Shuffle & 79.0 $\pm$ 0.3 & 86.4 $\pm$ 0.1 & 68.0 $\pm$ 0.3 & 49.8 $\pm$ 2.0 & 42.9 $\pm$ 0.4 \\
		& Ave. Loss & 78.0 $\pm$ 0.5 & 86.3 $\pm$ 0.5 & 66.5 $\pm$ 0.2 & 47.3 $\pm$ 2.1 & 41.1 $\pm$ 0.5 \\
		& Max Loss & 77.8 $\pm$ 0.8 & 85.7 $\pm$ 0.6 & 68.1 $\pm$ 0.6 & 48.0 $\pm$ 1.8 & 41.3 $\pm$ 0.5 \\
		\midrule
		\multirow{2}{*}{Inference} & Only $g_{\omega}^{(0)}$ & 80.2 $\pm$ 0.2 & 88.3 $\pm$ 0.4 & 69.7 $\pm$ 0.2 & 53.7 $\pm$ 0.6 & 44.3 $\pm$ 0.3 \\
		& Top-$K$ & 80.5 $\pm$ 0.9 & 88.6 $\pm$ 0.8 & 70.2 $\pm$ 0.7 & 53.6 $\pm$ 1.2 & 44.5 $\pm$ 0.6 \\
		\midrule
		\multicolumn{2}{c|}{\textit{Ours}} & 80.4 $\pm$ 0.0 & 88.3 $\pm$ 0.4 & 69.8 $\pm$ 0.1 & 53.6 $\pm$ 0.7 & 44.3 $\pm$ 0.1 \\
		\bottomrule
	\end{tabular}
\end{table*}

\subsection{Results on Toy Datasets} \label{sub:toy}

To provide an intuitive examination of the perturbation geometry induced by \ours, we construct a controlled toy experiment with progressively rotated domains.
Specifically, we generate a three-class classification problem and obtain different domains by rotating the input distribution with different angles. 
The domains at -$15^\circ$, $0^\circ$, and $15^\circ$ are utilized as source domains for training, while those at $5^\circ$, $30^\circ$, and $45^\circ$ serve as unseen target domains with different degrees of deviation from the source domains.
A more detailed description of the toy dataset is provided in Appendix \ref{sec:apx:toy}.
This controlled setting allows us to explicitly compare the target-induced predictive variation with the perturbation geometry constructed from the source-trained classifier, and to examine whether the generated perturbations provide meaningful coverage of unseen target variations.

As illustrated in Fig. \ref{fig:ours:toy}, the three target domains exhibit distinct degrees of distribution shift.
In SubFig.~(A), the $5^\circ$ target domain closely follows the source domains throughout training, whereas progressively larger gaps emerge for the $30^\circ$ and $45^\circ$ target domains.
A similar ordering is reflected in SubFig.~(E) and (F), where the magnitude of the target-induced variation increases substantially with the rotation angle.
Since the $5^\circ$ domain lies within the angular range spanned by the source domains, it behaves as an interpolative target and is well covered by the source-domain variations, resulting in nearly vanishing geometric discrepancies.
In contrast, the increasingly distant $30^\circ$ and $45^\circ$ domains induce progressively stronger functional deviations.

Interestingly, the curvature and sensitivity terms in SubFig.~(B) and (C) exhibit a characteristic rise-and-fall pattern.
At the early training stage, the classifier geometry and the induced perturbation structure are not yet well established, leading to relatively weak directional regularization.
As training proceeds, the classifier becomes increasingly discriminative while remaining sensitive to the explored perturbations, causing both terms to increase.
They subsequently decrease as optimization progresses and approach zero near convergence, indicating that the loss becomes progressively less curved and less sensitive along the explored functional directions.
This behavior is consistent with Prop. \ref{prop:ours:local}, where the two terms act as local curvature-and sensitivity-dependent regularizers and jointly encourage functional flatness along the induced perturbation geometry.

SubFig. (D) further demonstrates that the orthogonal component $\|\bm{e}_\mathcal{T}^\perp\|_2$ remains nearly zero across the target domains.
This indicates that the target-induced variations contain little component outside the explored perturbation subspace, supporting the classifier-induced geometry characterized in Lemma \ref{lem:ours:geometry}.
Finally, SubFig. (E) and (F) jointly characterize the magnitude and coverage of unseen target variations, which can gradually stabilize during training.
Hence, increasingly severe target shifts lead to larger functional deviations and somewhat larger approximation errors, but the dominant target variations remain well captured by the perturbations from the source-trained classifier.

\subsection{Results on Five Benchmarks}

For the architecture, our \ours {} aligns with the settings outlined in DomainBed \cite{gulrajani2021in}, wherein ResNet-50 has been selected as the backbone and the training-domain validation method has been employed for model selection.
Extensive experiments are constructed on five Benchmarks, i.e., VLCS, PACS, OfficeHome, TerraIncognita, and DomainNet.
The average results on these dataset are reported in Tab. \ref{tab:result_avg}.

Twenty recent strong comparison methods and two other representative methods are deployed to compare with our \ours.
These methods can be divided into seven categories: 1) \textit{distribution robust method} (GroupDRO \cite{sagawa2020distributionally}), 2) \textit{causal methods learning invariance} (IRM \cite{arjovsky2019invariant}, VREx \cite{krueger2021out}, EQRM \cite{eastwood2022probable}, TCRI \cite{salaudeen2024causally}), 3) \textit{gradient matching} (Fish \cite{shi2022gradient}, Fishr \cite{rame2022fishr}, GGA \cite{ballas2025gradient}), 4) \textit{representation distribution matching} (MMD \cite{li2018domain}, CORAL \cite{sun2016deep}, DANN\cite{ganin2016domain}, RDM \cite{nguyen2023domain}, I$^3$C \cite{zhou2025learning}, 5) \textit{meta-learning} (MLDG \cite{li2018learning}) 6) \textit{sharpness-aware methods} (SAGM \cite{wang2023sharpness}, CRSAM \cite{wu2024cr}, FSAM \cite{li2024friendly}, DA-SAM \cite{he2026navigating}, CGM \cite{choi2026beyond}) 7) and \textit{other variants} (Mixup \cite{yan2020improve}, Mixstyle \cite{zhou2024mixstyle}).
For more details, please refer to our Appendix \ref{sec:apx:exp}.

From Tab. \ref{tab:result_avg}, we can observe the following findings:
\textit{1)} Overall, our \ours{} achieves the best average performance across the five benchmarks.
In particular, it outperforms the second-best method by 0.9\%, which is substantially larger than the 0.1\% gap between the second- and third-best methods.
The improvement is especially pronounced on TerraIncognita, outperforming the strongest competitor by 2.4\%.
On PACS, \ours{} also improves over the previous best result by 0.8\%.
Although the gains on OfficeHome and DomainNet are less pronounced, our \ours{} remains competitive.
These results demonstrate that the overall improvement is not driven by a single benchmark, but is consistently maintained across diverse domain shifts.
\textit{2)} Compared with existing sharpness-aware methods, our \ours{} consistently achieves stronger overall performance.
Notably, compared with the recent baseline DA-SAM, \ours{} obtains clear gains on almost benchmarks.
It also compares favorably with CGM, even without explicitly balancing sharpness across source domains.
These results suggest that exploring local variations within the classifier-induced functional geometry provides an effective alternative to directly seeking sharpness-aware solutions through parameter-space perturbations.
\textit{3)} In addition, our \ours{} exhibits consistently small standard deviations across all five benchmarks, demonstrating stable performance over repeated runs.
Overall, these results show that \ours{} provides strong and robust generalization across diverse domain shifts.

\begin{figure*}[t]
	\centering
	\includegraphics[width=\linewidth]{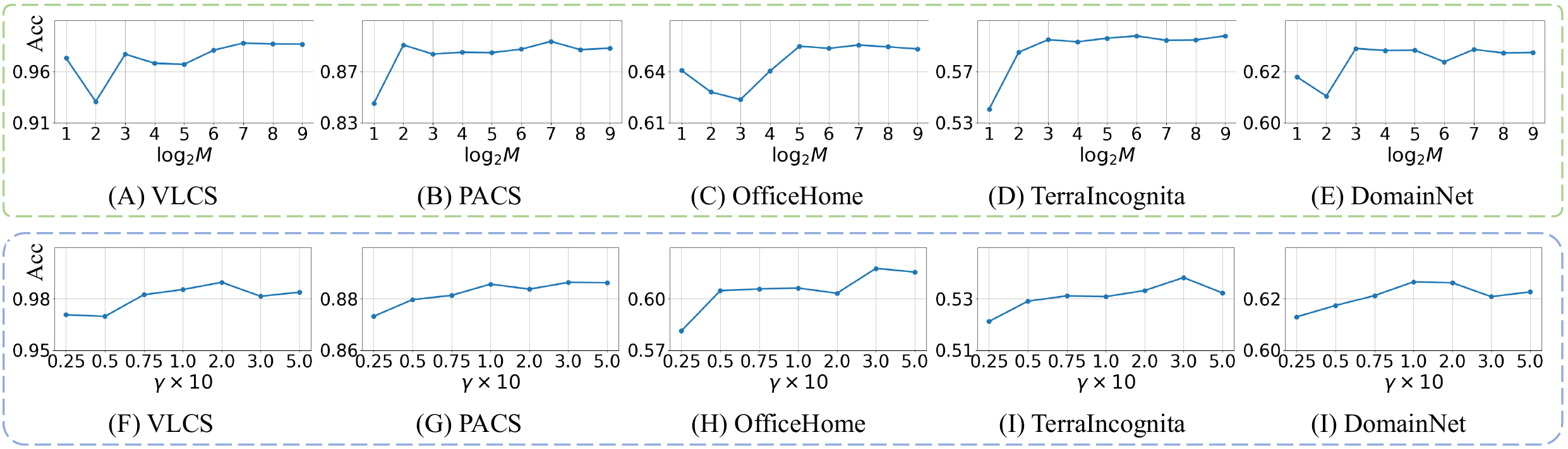}
	\caption{Hyperparameter sensitivity analysis of \ours{}. The top panel evaluates the number of perturbed classifiers $M$, while the bottom panel examines the perturbation magnitude $\gamma$.}
	\label{fig:ours:params}
\end{figure*}

\begin{table*}[t]
	\centering
	\caption{The time cost and peak GPU memory usage per batch compared to recent studies on representative Benchmarks.}
	\label{tab:ours:timecost}
	\begin{tabular}{ll| ccccccc}
		\toprule
		Dataset & Metric &  SAGM & TCRI & I$^3$C & GGA & DA-SAM & CGM & \textit{Ours} \\
		\midrule
		\multirow{2}{*}{PACS} & Time (s) & 0.486 & 0.432 & \underline{0.217} & 0.230 & 0.543 & 0.516 & \textbf{0.175} \\
		{} & Peak mem. (GiB) & 8.298 & 15.961 & \underline{8.209} & 8.609 & 10.265 & 13.104 & \textbf{8.147} \\
		\midrule
		\multirow{2}{*}{OfficeHome} & Time (s) & 0.500 & 0.445 & \underline{0.283} & 0.296 & 0.554 & 0.520 & \textbf{0.185} \\
		{} & Peak mem. (GiB) & 8.300 & 15.980 & \underline{8.271} & 8.612 & 10.273 & 13.109 & \textbf{8.264} \\
		\midrule
		\multirow{2}{*}{DomainNet} & Time (s) & 0.714 & 0.623 & \underline{0.406} & 0.461 & 0.766 & 0.817 & \textbf{0.293} \\
		{} & Peak mem. (GiB) & \underline{13.512} & 26.342 & \textbf{13.441} & 13.952 & 15.488 & 21.676 & 14.467 \\
		\bottomrule
	\end{tabular}
\end{table*}

In Tab. \ref{tab:ours:ablation}, we report the ablation results of \ours{} and make the following observations:
\textit{1)} The geometry-guided perturbation strategy plays a crucial role in improving generalization.
Replacing the proposed perturbations with \textbf{Isotropic} or \textbf{Shuffle} consistently degrades performance across all five benchmarks, highlighting the importance of exploiting classifier geometry and preserving class-relevant directional information.
\textit{2)} The SmoothMax objective effectively promotes flatness across diverse probing directions.
Replacing SmoothMax with either \textbf{Ave. Loss} or \textbf{Max Loss} consistently degrades performance across all five benchmarks.
While \textbf{Ave. Loss} treats all probing directions equally, \textbf{Max Loss} exclusively focuses on the worst-case direction.
In contrast, SmoothMax emphasizes high-loss probes through temperature-controlled weighting while retaining contributions from other directions, thereby encouraging joint optimization and flatness across diverse functional variations.
These results highlight the importance of balancing challenging and diverse probing directions rather than solely optimizing the worst case.
\textit{3)} The perturbed heads primarily contribute through training-time functional regularization. 
At inference, using \textbf{only $g_{\omega}^{(0)}$} achieves nearly identical accuracy to \ours, suggesting that the benefits of functional probing are largely incorporated into the learned predictor.
Although \textbf{Top-$K$} selection provides slightly higher accuracy on some benchmarks, it exhibits larger variance, while uniform averaging offers a more stable inference strategy.

From Fig. \ref{fig:ours:params}, \ours{} exhibits generally stable performance over a broad range of $M$ and $\gamma$.
Increasing the number of perturbed classifiers $M$ generally improves performance, while the gains gradually saturate as more functional directions are explored.
This suggests that a moderate number of perturbed classifiers is sufficient to characterize the local perturbation geometry.
Regarding the perturbation magnitude $\gamma$, overly small perturbations tend to provide insufficient functional exploration, whereas moderate values consistently achieve stronger performance across benchmarks.
Further increasing $\gamma$ brings limited gains and occasionally causes slight degradation, which is consistent with the local nature of our perturbation-based regularization.

From Tab. \ref{tab:ours:timecost}, \ours{} achieves the lowest per-batch training cost across all three benchmarks.
Compared with sharpness-aware methods, including SAGM, DA-SAM, and CGM, \ours{} substantially reduces training time by directly constructing functional perturbations from the classifier geometry, thereby avoiding additional gradient-based perturbation searches.
Moreover, \ours{} consistently outperforms recent strong competitors, including I$^3$C and GGA, in computational efficiency.
In terms of peak GPU memory usage, \ours{} achieves the lowest reported memory consumption on PACS and OfficeHome while remaining competitive on DomainNet.
These results \textit{demonstrate the favorable balance} among generalization performance, computational efficiency, and memory consumption achieved by \ours.

\section{Conclusion} \label{sec:con}

We develop a lightweight framework, namely Anticipating Shifts via Functional Probing (\ours), to promote local flatness along diverse explored functional directions.
\ours{} constructs perturbations guided by the classifier geometry and jointly optimizes them through a SmoothMax objective.
Theoretically, our analysis characterizes the induced perturbation structure and its implicit local regularization toward flatness.
Empirically, extensive experiments on five DG benchmarks demonstrate that \ours{} consistently improves generalization while maintaining high training efficiency.

A current limitation is that our \ours{} explores diverse functional variations guided by the classifier geometry, but its probing strategy primarily relies on a finite set of classifier-relevant directions.
Future work could extend this framework toward broader and more adaptive functional exploration to better capture complex predictive variations induced by unseen domain shifts.

\section*{Acknowledgements}

The main framework of this work was developed under the supervision of Professor Songcan Chen at Nanjing University of Aeronautics and Astronautics.

This work is supported by the Key Program of NSFC under Grant No.62376126 and No.6260072837.

\bibliography{ref}
\bibliographystyle{icml2027}

\newpage
\appendix
\onecolumn

\section{Theoretically Analysis} \label{sec:apx:theory}

\subsection{Proof of Lemma \ref{lem:ours:geometry}} \label{sub:apx:theory:lemma1}

\begin{proof}
	For each class $c$ and head $m$, define $\bm t_c^{(m)}\in\mathbb{R}^C$ by
	\begin{equation*} \label{eq:apx:contrast_coefficients}
		t_{c,j}^{(m)}= 
		\begin{cases}
			\alpha_{c, j}^{(m)}, & j \ne c, \\
			-\sum_{k \ne c} \alpha_{c,k}^{(m)}, & j = c.
		\end{cases}
	\end{equation*}
	Then, we can have
	\begin{equation*}
		\begin{cases}
			\bm{1}^\top\bm{t}_c^{(m)} & = 0, \\
			\bm{W}^\top \bm{t}_c^{(m)} & = \sum_{j \ne c}\alpha_{c,j}^{(m)}(\bm{w}_j-\bm{w}_c) = \mathcal{G}_c\bm{\alpha}_c^{(m)} = \bm{v}_c^{(m)}.
		\end{cases}
	\end{equation*}
	
	Set $\kappa_c^{(m)} = \gamma \|\bm{w}_c\|_2 / \|\bm{v}_c^{(m)}\|_2$ when $\bm{v}_c^{(m)} \ne \bm{0}$, and set $\kappa_c^{(m)} = 0$ otherwise.
	Define row $c$ of $\bm{A}^{(m)}$ as $\kappa_c^{(m)}\bm{t}_c^{(m)\top}$.
	It follows that $\bm{A}^{(m)}\bm{1} = \bm{0}$ and $\Delta\bm{W}^{(m)} = \bm{A}^{(m)}\bm{W}$.
	Multiplying by $\bm{z}$ gives
	\begin{equation*}
		\bm{e}^{(m)}(\bm{z}) = \bm{A}^{(m)}\bm{W}\bm{z} = \bm{A}^{(m)}(\bm{s}^{(0)}-\bm{b}).
	\end{equation*}
	where the $c$-th component can be denoted as
	\begin{equation*} \label{eq:apx:margin_recombination}
		e_c^{(m)}(\bm{z}) = \kappa_c^{(m)}\sum_{j \ne c}\alpha_{c,j}^{(m)} \big[(s_j^{(0)}-s_c^{(0)})-(b_j-b_c)\big].
	\end{equation*}
	Thus, each logit perturbation is expressed as a linear combination of the feature-dependent components of pairwise class-score differences.
	Moreover, since $\bm{A}^{(m)}\bm{1} = \bm{0}$, the transformation captures class-relative contrasts rather than defining a probability transition matrix.
	
	We next show that the constructed perturbations are confined to the class-contrast subspace and have bounded magnitude.
	By definition, $\bm{v}_c^{(m)}$ is a linear combination of pairwise class-weight differences and therefore belongs to $\mathcal S(\bm W)$ defined in Eq. \eqref{eq:ours:contrast_subspace}.
	Since $\Delta\bm w_c^{(m)}$ is obtained by scaling $\bm{v}_c^{(m)}$, we have $\Delta\bm w_c^{(m)} \in \mathcal S(\bm W)$.
	As $\bm\Pi_{\mathcal S}$ is the orthogonal projector onto $\mathcal S(\bm W)$, it follows that
	\begin{equation*}
		\Delta\bm W^{(m)} = \Delta\bm W^{(m)}\bm\Pi_{\mathcal S}.
	\end{equation*}
	Consequently,
	\begin{equation*}
		\bm e^{(m)}(\bm z) = \Delta\bm W^{(m)}\bm\Pi_{\mathcal S}\bm z = \bm e^{(m)}(\bm\Pi_{\mathcal S}\bm z),
	\end{equation*}
	which proves the first identity in Eq. \eqref{eq:ours:geometry_bound}.
	
	To characterize feature variations orthogonal to this subspace, let $\delta\bm{z} \in \mathcal{S}(\bm{W})^\perp$.
	By the definition of $\mathcal{S}(\bm{W})$, we can have
	\begin{equation*}
		(\bm{w}_i - \bm{w}_j)^\top \delta\bm{z} = 0, \quad \forall\, i,j.
	\end{equation*}
	Hence, $\bm{w}_i^\top \delta\bm z$ is identical across all classes, so there exists a scalar $a$ such that $\bm{W}\delta\bm{z} = a\bm{1}$.
	Moreover, the projection identity above implies
	\begin{equation*}
		\Delta\bm{W}^{(m)}\delta\bm{z} = \Delta\bm{W}^{(m)}\bm{\Pi}_{\mathcal{S}}\delta\bm{z} = \bm{0}.
	\end{equation*}
	Consequently,
	\begin{align*}
		\bm s^{(0)}(\bm{z} + \delta\bm{z}) &= \bm{s}^{(0)}(\bm{z}) + a\bm 1, \\
		\bm e^{(m)}(\bm{z} + \delta\bm{z}) &= \bm{e}^{(m)}(\bm{z}).
	\end{align*}
	Since softmax is invariant to a common additive shift,
	\begin{equation*}
		\operatorname{softmax}
		\!\left(\bm s^{(0)}(\bm z+\delta\bm z)\right)
		=
		\operatorname{softmax}
		\!\left(\bm s^{(0)}(\bm z)\right).
	\end{equation*}
	Thus, feature variations in $\mathcal S(\bm W)^\perp$ preserve the relative logits and softmax predictions of the reference classifier, while leaving the induced logit perturbations unchanged.
	
	Furthermore, the perturbation construction ensures that $\|\Delta\bm w_c^{(m)}\|_2 \leq \gamma\|\bm w_c\|_2$ for every $c$, implying $\|\Delta\bm W^{(m)}\|_F	\leq \gamma\|\bm W\|_F$.
	Combining this, we can yield
	\begin{align*}
		\|\bm e^{(m)}(\bm z)\|_2 &\leq \|\Delta\bm W^{(m)}\|_F \|\bm\Pi_{\mathcal S}\bm z\|_2 \\
		&\leq \gamma\|\bm W\|_F \|\bm\Pi_{\mathcal S}\bm z\|_2,
	\end{align*}
\end{proof}

Despite being constructed from distinct reference classes, all $\mathcal{G}_c$ span a shared class-contrast subspace $\mathcal{S}(\bm{W})$ of dimension at most $\min(r, C - 1)$.
Consequently, \ours{} confines the generated class-specific perturbation directions to this common discriminative subspace.
Since pairwise class-weight differences govern how relative class scores change with the features, this restriction grounds functional probing in the classifier's learned discriminative geometry.
This geometric constraint inherently serves as a discriminative inductive bias for functional probing, enabling the model to anticipate diverse predictive variations in unseen domains.

\subsection{A Reweighting Interpretation of SmoothMax Objective} \label{sec:apx:variational}

In the main manuscript, we adopt the per-sample SmoothMax objective in Eq. \eqref{eq:ours:loss}, which averages the exponentiated losses across the perturbed predictive functions before applying a logarithmic transformation.
Its derivatives with respect to the individual head losses show that higher-loss heads receive greater emphasis for each example.
Here, we clarify this implicit weighting through an equivalent formulation as loss reweighting with a KL penalty.

Let $l_m = \ell(\bm{s} + \bm{e}^{(m)},y)$, $Z = \sum_{m=0}^M\pi_m\exp(l_m/\tau)$, and $p_m=\frac{\pi_m\exp(l_m/\tau)}{Z}$, where $\pi_m = \frac{1}{M + 1}$.
For any $\bm{q} \in \mathcal{Q}_M$, where $\mathcal{Q}_M$ denotes the probability simplex over all heads, we have
\begin{align*}
	\tau\KL(\bm{q}\|\bm{p}) &= \tau\sum_{m=0}^{M}q_m \log \frac{q_m}{p_m}\\
	&= \tau \sum_{m=0}^{M} q_m \left(\log\frac{q_m}{\pi_m} - \frac{l_m}{\tau} + \log Z\right) \\
	&=\tau\KL(\bm{q}\|\bm{\pi}) - \sum_{m=0}^{M}q_ml_m+\mathcal{L}_i,
\end{align*}
Since the KL divergence $\KL(\bm{q}\|\bm{p})$ is non-negative, we can yield
\begin{equation} \label{eq:apx:variational_bound}
	\sum_m q_m l_m \leq \mathcal{L}_i + \tau \KL(\bm{q}\|\bm{\pi}).
\end{equation}

Here, equality holds when $\bm{q}=\bm{p}$, giving the exact identity
\begin{equation*} \label{eq:apx:variational_identity}
	\mathcal{L}_i = \max_{\bm{q} \in \mathcal{Q}_M} \left\{\sum_{m=0}^{M}q_m l_m - \tau\KL(\bm{q}\|\bm{\pi}) \right\}.
\end{equation*}
Therefore, the SmoothMax objective can be interpreted as maximizing a weighted average of the head losses while penalizing divergences from uniform weights.
The weighted-loss term favors placing more weight on high-loss heads, whereas the KL penalty encourages the weights to remain close to $\bm{\pi}$.
Moreover, the maximizing weights satisfy
\begin{equation*}
	\frac{\partial \mathcal{L}_i}{\partial l_m} = \frac{\tau}{Z} \frac{\partial Z}{\partial l_m} = p_m,
\end{equation*}
so they coincide exactly with the weights identified by the gradient analysis in the main manuscript.
Since the maximizing weights admit a closed-form expression, this variational representation requires no additional inner optimization loop.

Finally, Eq. \eqref{eq:apx:variational_bound} holds for any $\bm{q}\in\mathcal{Q}_M$ and can therefore be instantiated with the coefficients used to approximate target-domain predictive variations, which need not coincide with the maximizing weights $\bm{p}$.
This establishes the link between the training objective and the weighted combination of head losses employed in the proof of Prop. \ref{prop:robustness}, as detailed in the following subsection.

\subsection{Proof of Proposition \ref{prop:robustness}} \label{subsec:apx:prop1}

\begin{proof}
	For any $\bm{q}\in\mathcal{Q}_M$, we can define
	\begin{equation*}
		\bm{a}_{\bm{q}} = \sum_{m=0}^{M}q_m\bm{e}^{(m)}, \quad \bm{v}_{\bm{q}} = \bm{e}_{\mathcal T}-\bm{a}_{\bm{q}}.
	\end{equation*}
	where $\bm{a}_{\bm{q}}$ approximates the target deviation using the explored perturbations, while $\bm{v}_{\bm{q}}$ is the residual.
	Since $\sum_m q_m=1$, we can have
	\begin{equation*}
    	\bm{s} + \bm{a}_{\bm{q}} = \sum_{m=0}^{M}q_m \left(\bm{s}+\bm{e}^{(m)}\right).
	\end{equation*}
	Meanwhile, the cross-entropy objective is convex and globally $\sqrt{2}$-Lipschitz in logits under the Euclidean norm \cite{gonon2024path}. Therefore, we obtain the following inequality
	\begin{equation*}
    	\ell(\bm{s} + \bm{a}_{\bm{q}}, y) \leq \sum_{m=0}^{M} q_m \ell(\bm{s} + \bm{e}^{(m)}, y).
	\end{equation*}
	Then, combining Eq. \eqref{eq:apx:variational_bound} yields
	\begin{align*}
    	\ell(\bm{s} + \bm{e}_{\mathcal{T}}, y) &= \ell(\bm{s} + \bm{a}_{\bm{q}} + \bm{v}_{\bm{q}} ,y) \\
    	&\leq \ell(\bm{s} + \bm{a}_{\bm{q}}, y) + \sqrt{2}\|\bm{v}_{\bm{q}}\|_2 \hspace{4.5em} \vartriangleleft \sqrt{2}\textnormal{-Lipschitz continuity} \\
    	&\leq \sum_{m=0}^{M}q_m \ell(\bm{s} + \bm{e}^{(m)}, y) + \sqrt{2}\|\bm{v}_{\bm{q}}\|_2 \hspace{0.5em} \vartriangleleft \textnormal{Convexity} \\
    	&\leq \mathcal{L}_i + \tau \KL(\bm{q}\|\bm{\pi}) + \sqrt{2}\|\bm{v}_{\bm{q}}\|_2. \hspace{1.8em} \vartriangleleft \textnormal{Eq. \eqref{eq:apx:variational_bound}}
	\end{align*}
\end{proof}

To further demonstrate its geometric intuition, we can define the convex hull as
\begin{equation*}
    \mathcal{C}_i = \operatorname{conv}\{\bm{e}^{(0)},\ldots,\bm{e}^{(M)}\}.
\end{equation*}
Hence, a closest point $\bm{e}^{\dagger}$ to $\bm{e}_{\mathcal{T}}$ exists and can be represented by some $\bm{q}^{\dagger} \in \mathcal{Q}_M$, satisfying
\begin{equation*}
	\left\|\bm{e}_{\mathcal{T}} - \bm{e}^{\dagger}\right\|_2 = \left\|\bm{e}_{\mathcal{T}} - \sum_{m=0}^{M}q_m^{\dagger}\bm{e}^{(m)}\right\|_2 = \operatorname{dist}(\bm{e}_{\mathcal{T}},\mathcal{C}_i).
\end{equation*}
For the uniform reference weights $\pi_m = 1 / (M + 1)$,
\begin{align*}
    \KL(\bm{q}^{\dagger}\|\bm{\pi}) &= \sum_{m=0}^{M}q_m^{\dagger}\log q_m^{\dagger} + \log(M + 1) \\
    &\leq \log(M+1),
\end{align*}
where the inequality follows from $q_m^{\dagger}\in[0,1]$.
Combining with Eq. \eqref{eq:ours:robustness} yields
\begin{equation*}
    \ell(\bm{s} + \bm{e}_{\mathcal{T}}, y) \leq \mathcal{L}_i + \tau\log(M+1) + \sqrt{2}\operatorname{dist}(\bm{e}_{\mathcal{T}}, \mathcal{C}_i),
\end{equation*}
In particular, the distance term vanishes whenever $\bm{e}_{\mathcal{T}} \in \mathcal{C}_i$.
And, the result holds globally in logit space for every $\tau > 0$.

\subsection{Proof of Proposition \ref{prop:ours:local}} \label{sub:apx:theory:local}

\begin{proof}
	Let $\ell_0 = \ell(\bm{s}, y)$, $a_m = \bm{g}^\top\bm{e}^{(m)}$, and $b_m = \tfrac{1}{2}\bm{e}^{(m)\top}\bm{H}\bm{e}^{(m)}$.
	By the local Lipschitz continuity of the Hessian and $\|\bm{e}^{(m)}\|_2 \leq \varepsilon$, a second-order Taylor expansion gives
	\begin{equation*}
		\ell(\bm{s} + \bm{e}^{(m)}, y) - \ell_0 = a_m + b_m + \mathcal{O}(\varepsilon^3)
	\end{equation*}
	uniformly over the finite perturbation family.
	Then, define $d_m = \ell(\bm{s} + \bm{e}^{(m)}, y) - \ell_0$.
	For fixed $\tau > 0$, expanding the exponential and subsequently the logarithm around $d_m = 0$ yields
	\begin{align*}
		\mathcal{L}_i-\ell_0 &= \tau\log\mathbb{E}_m[\exp(d_m/\tau)] \\
		&= \mathbb{E}_m[d_m] + \frac{1}{2\tau} \big( \mathbb{E}_m[d_m^2] - (\mathbb{E}_m[d_m])^2 \big) + \mathcal{O}(\varepsilon^3) \\
		&= \mathbb{E}_m[a_m] + \mathbb{E}_m[b_m] + \frac{1}{2\tau}\operatorname{Var}_m(a_m) + \mathcal{O}(\varepsilon^3).
	\end{align*}
	where the second equality follows from $a_m = \mathcal{O}(\varepsilon)$ and $b_m = \mathcal{O}(\varepsilon^2)$.
	
	Furthermore, since $\|\bm{\mu}_e\|_2 \leq \varepsilon$ and $\bar{\bm{s}} = \bm{s} + \bm{\mu}_e$, a second-order Taylor expansion around $\bm{s}$ give
	\begin{equation*}
		\ell(\bar{\bm{s}}, y) = \ell_0 + \bm{g}^\top\bm{\mu}_e + \frac{1}{2}\bm{\mu}_e^\top\bm{H}\bm{\mu}_e + \mathcal{O}(\varepsilon^3).
	\end{equation*}
	Combining the above results, we obtain
	\begin{equation*}
		\mathcal{L}_i = \ell(\bar{\bm{s}}, y) + \frac{1}{2}\Tr(\bm{H}\bm{\Sigma}_e) + \frac{1}{2\tau}\bm{g}^\top\bm{\Sigma}_e\bm{g} + \mathcal{O}(\varepsilon^3).
	\end{equation*}
	which completes the proof.
\end{proof}

This expansion separates the effect of the mean perturbation, captured by $\ell(\bar{\bm{s}}, y)$, from the implicit regularization induced by variations across the perturbed functions.
A simple average of the perturbed losses already introduces the curvature term $\frac{1}{2}\Tr(\bm{H}\bm{\Sigma}_e)$, whereas SmoothMax further contributes $\frac{1}{2\tau}\bm{g}^{\top}\bm{\Sigma}_e\bm{g}$, which penalizes the variance of first-order loss changes across the explored functions.
For cross-entropy, both terms are nonnegative and jointly optimizing the perturbed functions with SmoothMax encourages lower local curvature and first-order sensitivity along the explored perturbation geometry, thereby promoting local functional flatness in these directions.

To further examine whether this local regularization can bound the loss increase under unseen perturbations, we first define the following term arising from the local expansion in Prop. \ref{prop:ours:local}:
\begin{equation*}
    \Omega_{\mathrm{NF}} = \frac{1}{2}\Tr(\bm{H}\bm{\Sigma}_e) + \frac{1}{2\tau}\bm{g}^\top\bm\Sigma_e\bm{g}.
\end{equation*}
where $\bm\Sigma_e$ characterizes the local geometry explored by the
perturbed predictive functions.

Furthermore, with a slight abuse of notation, we revisit the decomposition of $\bm{e}$ introduced in \ref{subsec:apx:prop1} as
\begin{equation*}
    \bm{e} = \bm{a} + \bm{v}, \quad \bm{a} = \bm\Sigma_e^{1/2}\bm{u}, \quad \|\bm{u}\|_2 \leq \epsilon,
\end{equation*}
where $\bm a$ denotes the component represented by the explored perturbation geometry, while $\bm{v}$ is the residual component not captured by it.
Equivalently, $\bm a$ lies in the covariance-induced ellipsoid
\begin{equation*}
    \mathcal{E}_{\epsilon}(\bm\Sigma_e) = \left\{\bm\Sigma_e^{1/2}\bm u: \|\bm u\|_2 \leq \epsilon\right\}.
\end{equation*}

With the $L_H$-Lipschitz assumption, a second-order Taylor expansion gives
\begin{align} \label{eq:apx:ellipsoid_bound}
    \ell(\bm{s} + \bm{e}, y) - \ell(\bm{s}, y) &\leq \bm{g}^\top\bm{a} + \frac{1}{2} \bm{a}^\top\bm{H}\bm{a} + \frac{L_H}{6} \|\bm{a}\|_2^3 + \sqrt{2}\|\bm{v}\|_2 \nonumber\\
    &\leq \epsilon\sqrt{\bm{g}^\top\bm\Sigma_e\bm{g}} + \frac{\epsilon^2}{2}\Tr(\bm{H}\bm\Sigma_e) + \frac{L_H}{6}\|\bm{a}\|_2^3 + \sqrt{2}\|\bm{v}\|_2 \nonumber\\
    &\leq \epsilon\sqrt{2\tau\Omega_{\mathrm{NF}}} + \epsilon^2\Omega_{\mathrm{NF}} + \frac{L_H}{6}\|\bm{a}\|_2^3 + \sqrt{2}\|\bm{v}\|_2.
\end{align}
The second inequality follows from Cauchy-Schwarz and
\begin{equation*}
    \lambda_{\max} \left(\bm\Sigma_e^{1/2} \bm{H} \bm\Sigma_e^{1/2}\right) \leq \Tr(\bm{H}\bm\Sigma_e),
\end{equation*}
where $\bm\Sigma_e^{1/2} \bm{H} \bm\Sigma_e^{1/2} \succeq 0$.
The last inequality follows directly from the nonnegativity of the
two components of $\Omega_{\mathrm{NF}}$.

Consistent with the discussion in \ref{subsec:apx:prop1}, Eq. \eqref{eq:apx:ellipsoid_bound} explicitly connects $\Omega_{\mathrm{NF}}$ to robustness within the explored perturbation geometry, while deviations outside this geometry are captured by the residual term $\bm{v}$.

Importantly, this result does not assume that $\bm\Sigma_e$ spans the entire logit space.
When $\bm\Sigma_e$ is singular, the ellipsoid is restricted to $\operatorname{Range}(\bm\Sigma_e)$, and deviations outside this range cannot be characterized solely by the Mahalanobis radius $\bm{e}^\top\bm\Sigma_e^\dagger\bm{e}$.
Such components are precisely represented by the residual $\bm{v}$.
For example, a single antithetic perturbation pair produces a covariance matrix of rank at most one, illustrating that the resulting local robustness is inherently directional rather than isotropic.

Finally, $\Omega_{\mathrm{NF}}$ should not be interpreted in isolation as a robustness measure, since its magnitude depends on the scale of the perturbation covariance.
Indeed, rescaling $\bm\Sigma_e$ by $c^2$ scales $\Omega_{\mathrm{NF}}$ by $c^2$, while the ellipsoidal radius required to represent the same covered deviation scales from $\rho$ to $\rho/c$.
Hence, the two leading terms in Eq. \eqref{eq:apx:ellipsoid_bound} remain unchanged.
This shows that robustness depends jointly on the regularization strength and the perturbation geometry it characterizes.

\section{Related Works}

Existing domain generalization (DG) methods improve generalization to unseen domains from several perspectives.
1) Distribution-matching methods seek domain-invariant representations by reducing distribution discrepancies among domains.
MMD \cite{li2018domain} aligns distributions through kernel mean embeddings, while CORAL \cite{sun2016deep} matches second-order representation statistics.
DANN \cite{ganin2016domain} introduced an additional domain classifier to interfere with the representations, so that they do not contain domain information.
I$^3$C \cite{zhou2025learning} incorporates class-aware invariance into cross-domain representation learning.
Meanwhile, multiple researches improve the invariance at the risk level.
For example, RDM \cite{nguyen2023domain} matches domain-wise risk distributions.
GroupDRO \cite{sagawa2020distributionally} optimizes worst-group performance, while VREx \cite{krueger2021out} reduces variation in risks across environments and EQRM \cite{eastwood2022probable} minimizes a high quantile of the domain-risk distribution.
Another invariance-based methods, such as IRM \cite{arjovsky2019invariant} and TCRI \cite{salaudeen2024causally}, exploit invariant predictors or causal regularization to suppress environment-dependent correlations.
2) Optimization-based methods instead regularize the learning dynamics across domains via gradient information.
Fish \cite{shi2022gradient} encourages agreement between domain-wise gradients, while Fishr \cite{rame2022fishr} aligns their gradient variances.
PGrad \cite{wang2023pgrad} extracts robust principal directions from optimization trajectories, and GGA \cite{ballas2025gradient} searches for parameter regions with improved cross-domain gradient alignment.
3) Meta-learning-based methods, such as MLDG \cite{li2018learning}, simulate domain shifts to improve generalizability.
4) Augmentation-based methods enlarge source-domain diversity through sample or feature interpolation to reduce domain gap, including Mixup \cite{yan2020improve} and MixStyle \cite{zhou2024mixstyle}.
In summary, these methods typically improve generalization through data-level manipulation or distribution-level regularization.

Another line of work, which is most closely related to our study, explicitly seeks flat solutions whose predictions are less sensitive to local parameter perturbations.
SWAD \cite{cha2021swad} promotes flat minima through dense and overfit-aware weight averaging, establishing a direct connection between flatness and domain generalization.
Several subsequent methods build upon sharpness-aware minimization (SAM) \cite{foret2021sharpnessaware}.
SAGM \cite{wang2023sharpness} combines neighborhood flatness with gradient matching to improve out-of-domain robustness.
MeCAM \cite{chen2024meta} further introduces a curvature-aware objective to encourage convergence toward flatter minima, while SFT \cite{li2025seeking} seeks flat minima that are more consistent across domain-specific loss landscapes.
DA-SAM \cite{he2026navigating} accounts for domain heterogeneity by adaptively adjusting the directions and magnitudes of sharpness-aware perturbations.
More recently, CGM \cite{choi2026beyond} estimates sharpness separately for each source domain and penalizes the squared coefficient of variation across domains.
Despite their effectiveness, many perturbation-based flatness-aware methods characterize local neighborhoods using generic parameter-space metrics and rely on additional gradient-based search to identify informative perturbations.
Such neighborhoods do not explicitly exploit the classifier's learned inter-class geometry when exploring predictive variations.
In contrast, our method constructs multiple classifier-conditioned perturbation directions directly from pairwise weight differences, inducing diverse functional probes without gradient-based perturbation search.

\section{The Details for Toy Data} \label{sec:apx:toy}

\begin{figure}[t]
	\centering
	\includegraphics[width=0.8\linewidth]{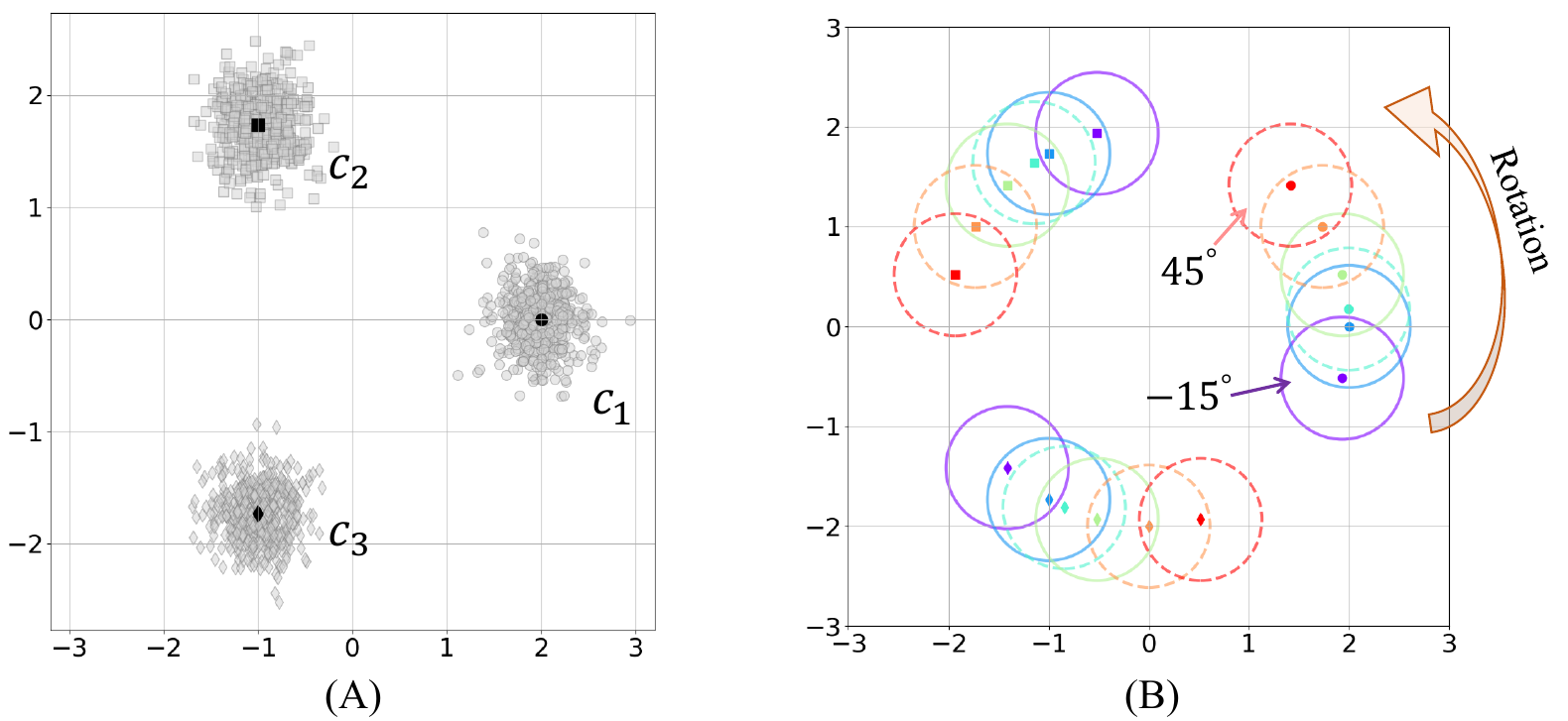}
	\caption{Illustration of rotated toy data. (A) represents samples randomly generated around three predefined class centers. (B) represents the rotated class distributions, where the dashed circle denotes the target domain and the others denote the source domains.}
	\label{fig:ours:apx:toy}
\end{figure}

As illustrated in Fig. \ref{fig:ours:apx:toy} (A), we construct a three-class two-dimensional toy dataset with class centers
\begin{equation*}
	\bm{\mu}_1 = (2,0), \quad \bm{\mu}_2 = (-1,\sqrt{3}), \quad	\bm{\mu}_3 = (-1,-\sqrt{3}),
\end{equation*}
which are evenly distributed on a circle and form an equilateral triangular configuration.

For each class $c$, latent samples are independently drawn from an isotropic Gaussian distribution,
\begin{equation*}
	\bm{u} = \bm{\mu}_c + 0.25\bm{\epsilon}, \quad \bm{\epsilon}\sim\mathcal{N}(\bm{0},\bm I).
\end{equation*}

Different domains are generated by rotating the latent samples while preserving their class labels.
Specifically, as illustrated in Fig. \ref{fig:ours:apx:toy} (B), a domain with rotation angle $\theta$ is obtained by
\begin{equation*}
	\bm{x}_{\theta} = \bm{R}_{\theta}\bm{u}, \quad
	\bm{R}_{\theta} = 
	\begin{bmatrix}
		\cos\theta & -\sin\theta \\
		\sin\theta & \cos\theta
	\end{bmatrix}.
\end{equation*}

We construct three source domains with rotation angles $-15^\circ$, $0^\circ$, and $15^\circ$.
Each source domain is independently sampled and contains $500$ examples per class, resulting in $1,500$ training samples per domain.
For evaluation, we independently sample a shared set of $300$ examples per class and rotate the same latent samples to $0^\circ$, $5^\circ$, $30^\circ$, and $45^\circ$.
The $0^\circ$ domain only serves as the reference domain, while the remaining three are treated as unseen target domains.
Using the same latent evaluation samples across different rotation angles ensures that their differences arise solely from the controlled rotational shift.

\section{Detailed Description of Experiments on Five Benchmarks} \label{sec:apx:exp}

\paragraph{Datasets}
Five commonly used DG benchmarks have been included in our main manuscript.
VLCS \cite{fang2013unbiased} consists of images from 4 different domains: Voc2007, LabelMe, Caltech101, Sun09.
It contains around 10,729 images from 5 different classes.
PACS \cite{li2017deeper} consists of images from 4 different domains: Art, Cartoon, Photo, Sketch.
It contains around 9,991 images from 7 different classes.
Office-Home \citep{venkateswara2017deep} consists of images from 4 different domains: Art, Clipart, Product and Real-World.
It contains around 15,500 images from 65 different categories.
TerraIncognita \citep{beery2018recognition} consists of images from 4 different domains: L100, L38, L43, L46.
It contains around 24,778 images from 10 different classes.
DomainNet \citep{peng2019moment}, which is the largest and most complex dataset currently available, consists of images from 6 domains: Clipart, Infograph, Painting, Quickdraw, Real, and Sketch.
It contains over 600,000 images from 345 different classes.
In addition to the aforementioned benchmarks, we also include RotatedMNIST \cite{ghifary2015domain} to validate our proposed \ours.
This dataset is divided into six domains by rotating the images at angles of 0°, 15°, 30°, 45°, 60°, and 75°, respectively.
Each domain consists of handwritten digit images from MNIST, covering 10 classes, i.e., digits 0-9.

\paragraph{Settings}
Following the settings on DomainBed \cite{gulrajani2021in}, we adopt ResNet-50 architecture as the backbone, and each input image is resized and cropped to 224$\times$224.
Adam is utilized as the optimizer.
The training data are randomly split into two parts: 80\% for training and 20\% for validation.
The best model on the validation split is selected to evaluate the target domain.
The training batch size is set to 32 per source domain for all benchmarks except OfficeHome and DomainNet, in which it is set to 64.
The test batch size is set to 64 for all benchmarks.
Maximum iteration $T$ is set to 5,000.
The default learning rate is set to $5e$-$5$.
Three independent trials are conducted, each with 20 randomly sampled hyperparameter configurations.
In \ours, the number of perturbed classifiers $M$ is sampled from $[2^{5}, 2^{7}]$, with a default value of 64.
The perturbation magnitude $\gamma$ is set to $0.2$ for all benchmarks except OfficeHome, in which it is set to 0.35.
Meanwhile, the temperature $\tau$ is set to $0.1$ for all benchmarks.
The codes are run on Python 3.10 and PyTorch 2.7 on Arch Linux with NVIDIA GeForce RTX 4090 and RTX 5090 GPUs.

\section{Empirical Analysis on the Real-World Benchmark}

\begin{figure}[ht!]
	\centering
	\includegraphics[width=\linewidth]{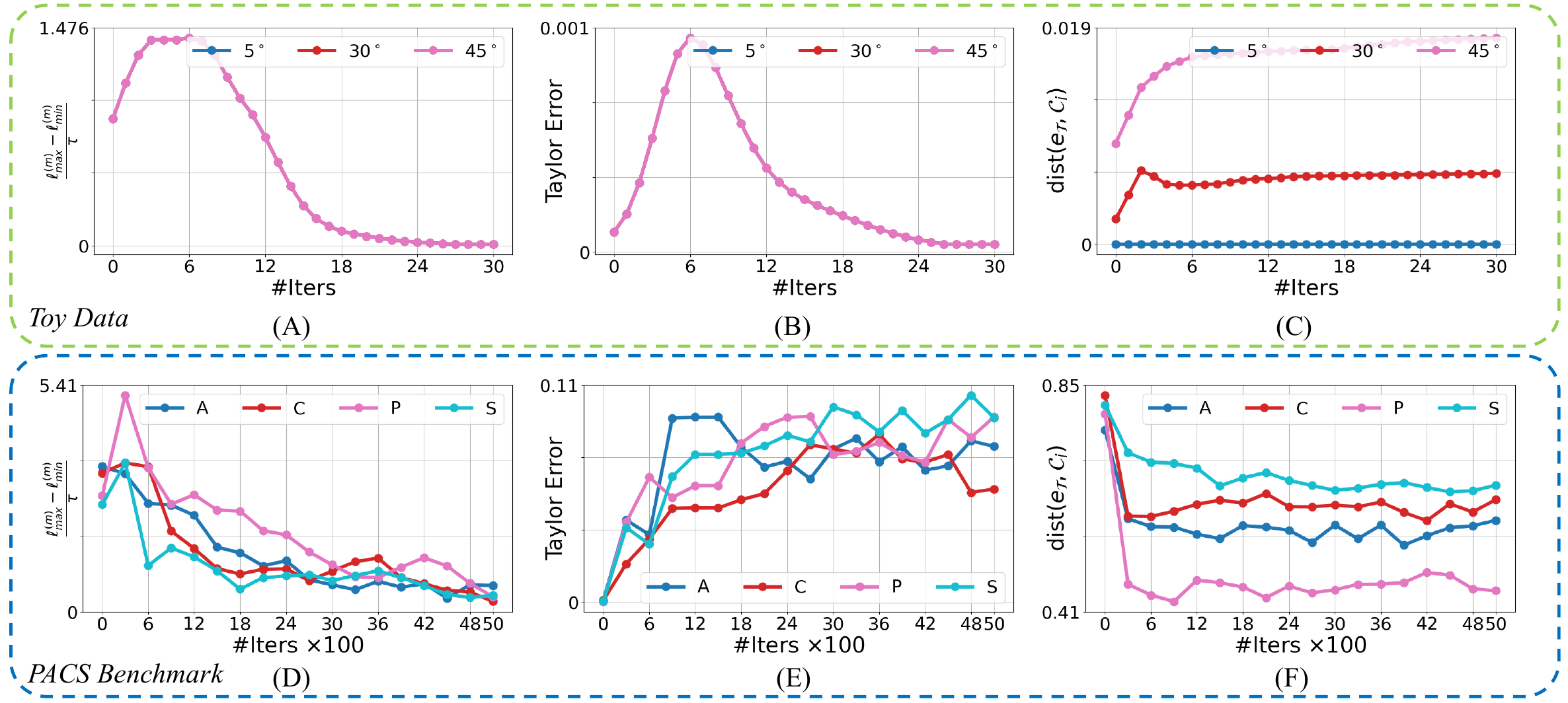}
	\caption{Empirical analysis on the toy dataset and PACS benchmark, in which SubFig. (A) and (D) report the temperature-normalized loss range; SubFig. (B) and (E) report the mean absolute Taylor error; SubFig. (C) and (F) report the distance between target-induced logit deviations and the convex hull of probe deviations.}
	\label{fig:app_real_display}
\end{figure}

In the main manuscript, illustrated in Fig. \ref{fig:ours:toy}, we leverage a rotated toy dataset as a controlled setting where domain shifts can be directly measured.
To further investigate our proposed \ours{} on real-world benchmarks, we take PACS as an example and provide three empirical measurements: 1) the temperature-normalized loss range, 2) the mean absolute Taylor error, and 3) the distance between target-induced logit deviations and the convex hull of probe deviations.

From Fig. \ref{fig:app_real_display}, we can make two key observations.
\textbf{First}, the theoretical properties are well supported under the controlled setting.
As illustrated in Figs. \ref{fig:app_real_display} (A) and (B), both the loss range across different probing directions and the Taylor approximation error gradually approach zero during training. This indicates that our method can learn a flat solution along the probing directions, consistent with our theoretical analysis.
\textbf{Second}, the real-world benchmark presents a more challenging scenario.
Compared with the controlled setting, PACS exhibits a noticeable Taylor approximation error in Fig. \ref{fig:app_real_display} (E).
Nevertheless, the loss range in Fig. \ref{fig:app_real_display} (D) steadily decreases during training, while the Taylor error remains stable without further increasing.
These observations suggest that our method still promotes flatness along the probing directions, even when the local approximation is imperfect.
Furthermore, although the convex-hull distance in Fig. \ref{fig:app_real_display} (F) does not vanish, its decreasing trend suggests that the constructed probes progressively improve their coverage of target-induced logit deviations.
\textbf{Overall}, these results suggest that, despite imperfect Taylor approximation and incomplete coverage of real-world domain shifts, our proposed \ours{} still effectively promotes flatness along the geometry-guided probing directions.

\section{Additional Experiments}

In this section, we provide more comprehensive experiments to further validate the effectiveness of our proposed \ours{} and elucidate the contributions of its key components.

\subsection{\ours{} with Different Classification Heads} \label{subsec:app:nonlinear}

In this subsection, to investigate the applicability of our \ours{} to different classifier architectures, we compare three classification heads, including \textit{1)} Affine Head (AH), as used in the main manuscript, \textit{2)} DomainBed Nonlinear Head (DNH), a nonlinear classifier provided by DomainBed \cite{gulrajani2021in}, and \textit{3)} Custom Nonlinear Head (CNH), an additional nonlinear classifier designed for further evaluation.
The latter two extend our evaluation to more complex classifiers with \textbf{nonlinear feature transformations} and \textbf{nonlinear decision functions}, respectively.

\begin{table}[t!]
	\centering
	\caption{Performance comparison between ERM and our \ours{} with different classifier architectures across five benchmarks. AH denotes the affine head utilized in the main manuscript, DNH denotes the DomainBed nonlinear head with nonlinear feature transformations, and CNH denotes a custom nonlinear head with nonlinear decision functions.}
	\label{tab:app_nonlinear}
	\begin{tabular}{l|l| cccccc}
		\toprule
		\multicolumn{2}{c|}{Methods} & VLCS & PACS & OfficeHome & TerraIncognita  & DomainNet & Avg \\
		\midrule
		\multirow{2}{*}{AH} & ERM          & 77.5 $\pm$ 0.4            & 85.5 $\pm$ 0.2            & 66.5 $\pm$ 0.3            & 46.1 $\pm$ 1.8            & 40.9 $\pm$ 0.3            & 63.3                      \\
		& \ours                             & 80.4 $\pm$ 0.0   & 88.3 $\pm$ 0.4   & 69.8 $\pm$ 0.1 & 53.6 $\pm$ 0.7   & 44.3 $\pm$ 0.1            & 67.3             \\
		\midrule
		\multirow{2}{*}{DNH} & ERM & 79.6 $\pm$ 0.3 & 87.0 $\pm$ 0.4 & 66.5 $\pm$ 0.2 & 50.6 $\pm$ 0.2 & 42.2 $\pm$ 0.3 & 65.2 \\
		& \ours  & 81.0 $\pm$ 0.1 & 88.6 $\pm$ 0.3 & 70.5 $\pm$ 0.2 & 54.4 $\pm$ 0.3 & 45.9 $\pm$ 0.2 & 68.1 \\
		\midrule
		\multirow{2}{*}{CNH} & ERM & 76.0 $\pm$ 0.5 & 86.9 $\pm$ 0.1 & 65.7 $\pm$ 0.1 & 46.9 $\pm$ 2.1 & 40.6 $\pm$ 0.5 & 63.2 \\
		& \ours & 79.6 $\pm$ 0.1 & 88.5 $\pm$ 0.2 & 68.1 $\pm$ 0.2 & 53.8 $\pm$ 1.0 & 44.4 $\pm$ 0.2 & 66.9 \\
		\bottomrule
	\end{tabular}
\end{table}

The DNH adopts a three-layer MLP with two ReLU activations, progressively reducing the feature dimension to one-half and one-quarter of the input dimension.
For DNH, our \ours{} applies geometry-guided perturbations to the final affine layer, while sharing the preceding nonlinear transformations across probing directions.

The CNH consists of $K$ parallel MLP branches, whose outputs are nonlinearly aggregated via LogSumExp.
For CNH, our \ours{} \ours independently perturbs the final affine layer of each branch, yielding $M \times K$ outputs for $M$ probing directions.
The outputs from the $K$ branches are then aggregated for each probing direction as follows:
\begin{equation*}
	\tilde{s}^{(m)}_c = \log\left(\sum_{k=1}^{K}\exp\left(\tilde{s}^{(m,k)}_c\right)\right).
\end{equation*}

From Tab. \ref{tab:app_nonlinear}, we make two key observations.
\textbf{First}, our \ours{} consistently outperforms the corresponding ERM baselines across all five benchmarks under both nonlinear classifier architectures, achieving average improvements of 2.9\% and 3.7\% with DNH and CNH, respectively.
Notably, these improvements remain substantial on challenging benchmarks such as TerraIncognita and DomainNet.
\textbf{Second}, the consistent gains under DNH and CNH suggest that geometry-guided functional probing remains effective even when the overall classifier involves nonlinear feature transformations or nonlinear decision functions.
These results further demonstrate the applicability of our \ours{} beyond simple affine classifiers.

\subsection{Compatibility with SWAD}

In this subsection, to investigate the compatibility of \ours{} with existing flatness-oriented methods, we additionally compare it with SWAD \cite{cha2021swad} and evaluate their combination, alongside SAM+SWAD and DA-SAM+SWAD.

\begin{table}[t]
	\centering
	\caption{Performance comparison of different methods w/ and w/o SWAD on five benchmarks. The results of all competing methods reported in this table are taken from DA-SAM \cite{he2026navigating}.}
	\label{tab:app_swad}
	\begin{tabular}{l lllc | cc}
		\toprule
		Methods & VLCS & PACS & TerraIncognita & Avg & OfficeHome  & DomainNet \\
		\midrule
		ERM         & 77.5 $\pm$ 0.4            & 85.5 $\pm$ 0.2            & 46.1 $\pm$ 1.8            &  69.7          & 66.5 $\pm$ 0.3            & 40.9 $\pm$ 0.3                      \\
		ERM\swad    & 79.1 $\pm$ 0.1 & 88.1 $\pm$ 0.1 & 50.0 $\pm$ 0.3 & 72.4 & 70.6 $\pm$ 0.2 & 46.5 $\pm$ 0.1 \\
		\midrule
		SAM         & 78.2 $\pm$ 0.5 & 85.3 $\pm$ 1.0 & 45.7 $\pm$ 0.9 & 69.7 &  68.0 $\pm$ 0.8 & 43.4 $\pm$ 0.1 \\
		SAM\swad    & 78.5 & 87.1 & 45.3 & 70.3 & - & - \\
		\midrule
		DA-SAM      & 79.6 $\pm$ 0.8            & 87.5 $\pm$ 0.4 & 50.0 $\pm$ 0.2            & 72.4 & 68.4 $\pm$ 0.3            & 44.5 $\pm$ 0.2           \\
		DA-SAM\swad & 79.1 & 88.0 & 50.9 & 72.7 & - & -\\
		\midrule
		\ours       & 80.4 $\pm$ 0.0   & 88.3 $\pm$ 0.4 & 53.6 $\pm$ 0.7 & 74.1 & 69.8 $\pm$ 0.1 & 44.3 $\pm$ 0.1 \\
		\ours\swad  & 80.0 $\pm$ 0.1   & 89.0 $\pm$ 0.1 & 54.3 $\pm$ 0.2 & 74.4 & 71.6 $\pm$ 0.1 & 47.1 $\pm$ 0.1 \\
		\bottomrule
	\end{tabular}
\end{table}

From Tab. \ref{tab:app_swad}, \ours{}+SWAD achieves superior performance to SWAD across all five benchmarks.
Incorporating SWAD further improves the average accuracy of \ours{} by 0.3\% on the first three benchmarks, with more pronounced gains of 1.8\% and 2.8\% on OfficeHome and DomainNet, respectively.
These results suggest that \ours{} and SWAD offer complementary benefits. 
While SWAD seeks flatter minima through parameter averaging, \ours{} promotes robustness to class-geometry-guided function variations.
Their combination further improves generalization, indicating that the proposed function-space robustness provides benefits beyond conventional weight averaging.

\subsection{Architectural Generalizability}

Our main experiments utilize ResNet-50 as the backbone, consistent with the standard DomainBed protocol \cite{gulrajani2021in}.
To assess the effectiveness of \ours{} with a different architecture, we compare it with SWAD \cite{cha2021swad}, SMA \cite{arpit2022ensemble}, and DA-SAM \cite{he2026navigating}.
All methods in this comparison use the same ViT-Base/16 backbone \cite{dosovitskiy2020image} pretrained with CLIP \cite{radford2021learning}.

From Tab. \ref{tab:app_vit_pacs}, we can draw the following observations.
\textbf{First}, our \ours{} consistently achieves the best overall performance with the ViT-B/16 architecture, outperforming competing methods in the vast majority of individual cases.
\textbf{Second}, compared with ERM, \ours{} delivers substantial performance improvements, further demonstrating its effectiveness across different network architectures.
\textbf{Third}, while DA-SAM achieves competitive performance, it requires costly gradient-based perturbation searches, whereas \ours{} efficiently explores classifier-guided functional variations.
Given its computational advantages observed with ResNet-50 in Tab. \ref{tab:ours:timecost} of the main manuscript, our \ours{} would offer a more favorable balance between generalizability and computational efficiency.

\begin{table}[t]
	\centering
	\caption{Accuracy Comparison on PACS Benchmark using ViT-B/16 backbone. The results of all competing methods reported in this table are taken from DA-SAM \cite{he2026navigating}.}
	\label{tab:app_vit_pacs}
	\begin{tabular}{l cccc c}
		\toprule		
		\textbf{Methods} & \textbf{A} & \textbf{C} & \textbf{P} & \textbf{S} & \textbf{Avg} \\
		\midrule
		ERM     & 96.5 & \underline{95.3} & \underline{96.2} & 86.5 & 93.7 \\
		SWAD    & - & - & - & - & 91.3 \\
		SMA     & - & - & - & - & 92.1 \\
		DA-SAM  & \textbf{97.6} & 94.4 & \textbf{99.6} & \underline{89.5} & \underline{95.3} \\
		\midrule
		\ours   & \underline{97.4} & \textbf{95.7} & \textbf{99.6} & \textbf{89.6} & \textbf{95.6} \\
		\bottomrule
	\end{tabular}
\end{table}

\subsection{Full Experimental Results}

In this subsection, we provide the complete results on all benchmarks in Tab. \ref{tab:app_rotatedmnist}-\ref{tab:app_domainnet}.
\ours{} achieves the best performance in most cases, further demonstrating its effectiveness across diverse domain shifts.
In addition to the five benchmarks reported in the main paper, we further evaluate \ours{} on RotatedMNIST, a controlled benchmark that complements our toy experiments in Appendix \ref{sec:apx:toy}.
From Tab. \ref{tab:app_rotatedmnist}, our \ours{} achieves the best average performance and outperforms competing methods on almost cases, further demonstrating its effectiveness.
Notably, the improvements are particularly pronounced on the 0° and 75° domains, whose rotation angles fall outside the range covered by the source domains, representing more challenging extrapolation scenarios.
By exploiting inter-class geometry to construct classifier perturbations, \ours{} explores plausible variations in the prediction function without explicitly synthesizing new domains, thereby encouraging robust class discrimination beyond the observed training conditions.
In contrast, the relatively modest improvements on intermediate domains suggest that \ours{} maintains competitive performance under interpolative shifts while offering greater benefits in more challenging extrapolation scenarios.

\begin{table}[ht!]
	\centering
	\tabcolsep 0.5em
	\caption{Overall results on the RotatedMNIST benchmark. The results of all competing methods reported in this table are taken from GGA \cite{ballas2025gradient}. The best and second-best results are highlighted in \textbf{bold} and \underline{underlined}, respectively.}
	\label{tab:app_rotatedmnist}
	\begin{tabular}{lccccccc}
		\toprule
		\textbf{Algorithm} & \textbf{0} & \textbf{15} & \textbf{30} & \textbf{45} & \textbf{60} & \textbf{75} & \textbf{Avg} \\
		\midrule
		ERM       & 95.1 $\pm$ 0.6            & 98.7 $\pm$ 0.2            & 98.7 $\pm$ 0.2            & 98.7 $\pm$ 0.2            & 98.8 $\pm$ 0.1            & 95.6 $\pm$ 0.4            & 97.6                      \\
		IRM       & 95.5 $\pm$ 0.4            & 98.7 $\pm$ 0.2            & 98.7 $\pm$ 0.1            & 98.5 $\pm$ 0.3            & 98.7 $\pm$ 0.1            & \underline{96.1 $\pm$ 0.1}& 97.7                      \\
		VREx      & \underline{95.7 $\pm$ 0.6}& \underline{98.9 $\pm$ 0.2}& 98.7 $\pm$ 0.1            & \underline{98.9 $\pm$ 0.2}& \underline{98.9 $\pm$ 0.1}& 95.8 $\pm$ 0.4            & \underline{97.8}          \\
		GGA       & 95.1 $\pm$ 0.8            & \textbf{99.0 $\pm$ 0.1}   & \underline{99.0 $\pm$ 0.3}& 98.8 $\pm$ 0.1            & 98.8 $\pm$ 0.2            & \underline{96.1 $\pm$ 0.4}& \underline{97.8}          \\
		SAGM      & 95.4 $\pm$ 0.4            & \underline{98.9 $\pm$ 0.1}& 98.9 $\pm$ 0.1            & \underline{98.9 $\pm$ 0.1}& \underline{98.9 $\pm$ 0.1}& 95.9 $\pm$ 0.5            & \underline{97.8}          \\
		\midrule
		\ours     & \textbf{96.4 $\pm$ 0.2}   & 98.8 $\pm$ 0.0            & \textbf{99.2 $\pm$ 0.1}   & \textbf{99.1 $\pm$ 0.1}   & \textbf{99.2 $\pm$ 0.0}   & \textbf{96.5 $\pm$ 0.3}   & \textbf{98.2}             \\
		\bottomrule
	\end{tabular}
\end{table}

\begin{table}[ht!]
	\centering
	\small
	\caption{Overall results on VLCS Benchmark.}
	\label{tab:app_vlcs}
	\begin{tabular}{lccccc}
		\toprule 
		\textbf{Methods} & \textbf{C} & \textbf{L} & \textbf{S} & \textbf{V} & \textbf{Avg} \\
		\midrule                  \\
		ERM       & 97.7 $\pm$ 0.4            & 64.3 $\pm$ 0.9            & 73.4 $\pm$ 0.5            & 74.6 $\pm$ 1.3            & 77.5                      \\
		Mixup     & 98.3 $\pm$ 0.6            & 64.8 $\pm$ 1.0            & 72.1 $\pm$ 0.5            & 74.3 $\pm$ 0.8            & 77.4                      \\
		DANN      & 99.0 $\pm$ 0.3            & 65.1 $\pm$ 1.4            & 73.1 $\pm$ 0.3            & 77.2 $\pm$ 0.6            & 78.6                      \\
		MLDG      & 97.4 $\pm$ 0.2            & 65.2 $\pm$ 0.7            & 71.0 $\pm$ 1.4            & 75.3 $\pm$ 1.0            & 77.2                      \\
		GroupDRO  & 97.3 $\pm$ 0.3            & 63.4 $\pm$ 0.9            & 69.5 $\pm$ 0.8            & 76.7 $\pm$ 0.7            & 76.7                      \\
		IRM       & 98.6 $\pm$ 0.1            & 64.9 $\pm$ 0.9            & 73.4 $\pm$ 0.6            & 77.3 $\pm$ 0.9            & 78.6                      \\
		VREx      & 98.4 $\pm$ 0.3            & 64.4 $\pm$ 1.4            & 74.1 $\pm$ 0.4            & 76.2 $\pm$ 1.3            & 78.3                      \\
		EQRM      & 98.3 $\pm$ 0.0            & 63.7 $\pm$ 0.8            & 72.6 $\pm$ 1.0            & 76.7 $\pm$ 1.1            & 77.8                      \\
		Fish      & -                         & -                         & -                         & -                         & 77.8                      \\
		Fishr     & 98.9 $\pm$ 0.3            & 64.0 $\pm$ 0.5            & 71.5 $\pm$ 0.2            & 76.8 $\pm$ 0.7            & 77.8                      \\
		CORAL     & 98.3 $\pm$ 0.1            & 66.1 $\pm$ 1.2            & 73.4 $\pm$ 0.3            & 77.5 $\pm$ 1.2            & 78.8                      \\
		MMD       & 97.7 $\pm$ 0.1            & 64.0 $\pm$ 1.1            & 72.8 $\pm$ 0.2            & 75.3 $\pm$ 3.3            & 77.4                      \\
		Mixstyle  & 98.6 $\pm$ 0.3            & 64.5 $\pm$ 1.1            & 72.6 $\pm$ 0.5            & 75.7 $\pm$ 1.7            & 77.8                      \\
		RDM       & 98.1 $\pm$ 0.2            & 64.9 $\pm$ 0.7            & 72.6 $\pm$ 0.5            & 77.9 $\pm$ 1.2            & 78.4                      \\
		TCRI      & \underline{99.1 $\pm$ 0.4}& 67.2 $\pm$ 0.6            & 74.4 $\pm$ 0.6            & 79.0 $\pm$ 0.6            & 79.9                      \\
		I$^3$C    & 98.8 $\pm$ 0.2            & \underline{67.5 $\pm$ 0.6}& 72.1 $\pm$ 2.0            & \underline{80.2 $\pm$ 0.8}& 79.6                      \\
		GGA       & \underline{99.1 $\pm$ 0.2}& \underline{67.5 $\pm$ 0.6}& 75.1 $\pm$ 0.3            & 78.0 $\pm$ 0.1            & 79.9                      \\
		\midrule
		SAGM      & 98.4 $\pm$ 0.6            & 65.1 $\pm$ 1.1            & 74.1 $\pm$ 0.5            & 78.6 $\pm$ 2.4            & 79.0                      \\
		CRSAM     & 99.0 $\pm$ 0.4            & 63.7 $\pm$ 0.8            & 73.8 $\pm$ 0.5            & 79.8 $\pm$ 1.4            & 79.1                      \\
		FSAM      & 98.9 $\pm$ 0.2            & 64.5 $\pm$ 0.4            & 74.1 $\pm$ 1.0            & 80.0 $\pm$ 1.0            & 79.4                      \\
		DA-SAM    & 98.7 $\pm$ 0.2            & 65.9 $\pm$ 1.3            & \underline{75.2 $\pm$ 0.8}& 78.8 $\pm$ 1.3            & 79.6                      \\
		CGM       & \textbf{99.3 $\pm$ 0.0}   & 66.0 $\pm$ 0.2            & 73.6 $\pm$ 0.2            & \textbf{81.6 $\pm$ 0.2}   & \underline{80.1}          \\
		\midrule
		\ours     & 99.0 $\pm$ 0.0            & \textbf{67.6 $\pm$ 0.7}   & \textbf{75.8 $\pm$ 0.7}   & 79.1 $\pm$ 0.5            & \textbf{80.4}             \\
		\midrule
		\midrule
		\ours\swad& 99.4 $\pm$ 0.2            & 65.4 $\pm$ 0.3            & 75.8 $\pm$ 0.6            & 79.4 $\pm$ 0.4            & 80.0                      \\
		\bottomrule
	\end{tabular}
\end{table}

\begin{table}[t!]
	\centering
	\small
	\caption{Overall results on PACS Benchmark.}
	\label{tab:app_pacs}
	\begin{tabular}{lccccc}
		\toprule 
		\textbf{Methods} & \textbf{A} & \textbf{C} & \textbf{P} & \textbf{S} & \textbf{Avg} \\
		\midrule
		ERM       & 84.7 $\pm$ 0.4            & 80.8 $\pm$ 0.6            & 97.2 $\pm$ 0.3            & 79.3 $\pm$ 1.0            & 85.5                      \\
		Mixup     & 86.1 $\pm$ 0.5            & 78.9 $\pm$ 0.8            & 97.6 $\pm$ 0.1            & 75.8 $\pm$ 1.8            & 84.6                      \\
		DANN      & 86.4 $\pm$ 0.8            & 77.4 $\pm$ 0.8            & 97.3 $\pm$ 0.4            & 73.5 $\pm$ 2.3            & 83.6                      \\
		MLDG      & 85.5 $\pm$ 1.4            & 80.1 $\pm$ 1.7            & 97.4 $\pm$ 0.3            & 76.6 $\pm$ 1.1            & 84.9                      \\
		GroupDRO  & 83.5 $\pm$ 0.9            & 79.1 $\pm$ 0.6            & 96.7 $\pm$ 0.3            & 78.3 $\pm$ 2.0            & 84.4                      \\
		IRM       & 84.8 $\pm$ 1.3            & 76.4 $\pm$ 1.1            & 96.7 $\pm$ 0.6            & 76.1 $\pm$ 1.0            & 83.5                      \\
		VREx      & 86.0 $\pm$ 1.6            & 79.1 $\pm$ 0.6            & 96.9 $\pm$ 0.5            & 77.7 $\pm$ 1.7            & 84.9                      \\
		EQRM      & 86.5 $\pm$ 0.4            & 82.1 $\pm$ 0.7            & 96.6 $\pm$ 0.2            & 80.8 $\pm$ 0.2            & 86.5                      \\
		Fish      & -                         & -                         & -                         & -                         & 85.5                      \\
		Fishr     & 88.4 $\pm$ 0.2            & 78.7 $\pm$ 0.7            & 97.0 $\pm$ 0.1            & 77.8 $\pm$ 2.0            & 85.5                      \\
		CORAL     & 88.3 $\pm$ 0.2            & 80.0 $\pm$ 0.5            & 97.5 $\pm$ 0.3            & 78.8 $\pm$ 1.3            & 86.2                      \\
		MMD       & 86.1 $\pm$ 1.4            & 79.4 $\pm$ 0.9            & 96.6 $\pm$ 0.2            & 76.5 $\pm$ 0.5            & 84.6                      \\
		Mixstyle  & 86.8 $\pm$ 0.5            & 79.0 $\pm$ 1.4            & 96.9 $\pm$ 0.1            & 78.5 $\pm$ 2.3            & 85.3                      \\
		RDM       & 88.4 $\pm$ 0.2            & 81.3 $\pm$ 1.6            & 97.1 $\pm$ 0.1            & 81.8 $\pm$ 1.1            & 87.1                      \\
		TCRI      & 87.8 $\pm$ 0.7            & 81.8 $\pm$ 0.6            & \textbf{98.1 $\pm$ 0.4}   & 80.3 $\pm$ 0.4            & 87.0                      \\
		I$^3$C    & \underline{89.2 $\pm$ 1.1}& 80.6 $\pm$ 1.3            & 97.7 $\pm$ 0.6            & 81.4 $\pm$ 0.6            & 87.1                      \\
		GGA       & 88.8 $\pm$ 0.2            & 80.1 $\pm$ 0.3            & 97.3 $\pm$ 0.2            & 81.2 $\pm$ 0.5            & 87.3                      \\
		\midrule
		SAGM      & 87.6 $\pm$ 0.4            & 81.8 $\pm$ 0.5            & 97.2 $\pm$ 0.1            & 81.3 $\pm$ 2.1            & 86.9                      \\
		CRSAM     & 86.7 $\pm$ 0.5            & 80.5 $\pm$ 1.6            & 96.4 $\pm$ 0.5            & 77.8 $\pm$ 2.4            & 85.4                      \\
		FSAM      & 87.6 $\pm$ 1.1            & 80.2 $\pm$ 0.7            & 95.4 $\pm$ 0.4            & \textbf{82.8 $\pm$ 0.7}   & 86.5                      \\
		DA-SAM    & 88.6 $\pm$ 0.8            & \underline{82.9 $\pm$ 0.4}& 96.7 $\pm$ 0.3            & 81.9 $\pm$ 1.2            & \underline{87.5}          \\
		CGM       & 88.3 $\pm$ 0.3            & 82.1 $\pm$ 1.2            & 97.2 $\pm$ 0.3            & \underline{82.2 $\pm$ 0.7}& \underline{87.5}          \\
		\midrule
		\ours     & \textbf{89.4 $\pm$ 0.4}   & \textbf{84.0 $\pm$ 0.5}   & \underline{98.0 $\pm$ 0.3}& 81.9 $\pm$ 0.8            & \textbf{88.3}             \\
		\midrule
		\midrule
		\ours\swad& 90.3 $\pm$ 0.2            & 83.5 $\pm$ 0.3            & 98.5 $\pm$ 0.1            & 83.6 $\pm$ 0.6            & 89.0                      \\
		\bottomrule
	\end{tabular}
\end{table}

\begin{table}[t!]
	\centering
	\small
	\caption{Overall results on OfficeHome Benchmark.}
	\label{tab:app_officehome}
	\begin{tabular}{lccccc}
		\toprule 
		\textbf{Methods}   & \textbf{A}           & \textbf{C}           & \textbf{P}           & \textbf{R}           & \textbf{Avg}         \\
		\midrule
		ERM       & 61.3 $\pm$ 0.7            & 52.4 $\pm$ 0.3            & 75.8 $\pm$ 0.1            & 76.6 $\pm$ 0.3            & 66.5                      \\
		Mixup     & 62.4 $\pm$ 0.8            & 54.8 $\pm$ 0.6            & 76.9 $\pm$ 0.3            & 78.3 $\pm$ 0.2            & 68.1                      \\
		DANN      & 59.9 $\pm$ 1.3            & 53.0 $\pm$ 0.3            & 73.6 $\pm$ 0.7            & 76.9 $\pm$ 0.5            & 65.8                      \\
		MLDG      & 61.5 $\pm$ 0.9            & 53.2 $\pm$ 0.6            & 75.0 $\pm$ 1.2            & 77.5 $\pm$ 0.4            & 66.8                      \\
		GroupDRO  & 60.4 $\pm$ 0.7            & 52.7 $\pm$ 1.0            & 75.0 $\pm$ 0.7            & 76.0 $\pm$ 0.7            & 66.0                      \\
		IRM       & 58.9 $\pm$ 2.3            & 52.2 $\pm$ 1.6            & 72.1 $\pm$ 2.9            & 74.0 $\pm$ 2.5            & 64.3                      \\
		VREx      & 60.7 $\pm$ 0.9            & 53.0 $\pm$ 0.9            & 75.3 $\pm$ 0.1            & 76.6 $\pm$ 0.5            & 66.4                      \\
		EQRM      & 60.5 $\pm$ 0.1            & 56.0 $\pm$ 0.2            & 76.1 $\pm$ 0.4            & 77.4 $\pm$ 0.3            & 67.5                      \\
		Fish      & -                         & -                         & -                         & -                         & 68.6                      \\
		Fishr     & 62.4 $\pm$ 0.5            & 54.4 $\pm$ 0.4            & 76.2 $\pm$ 0.5            & 78.3 $\pm$ 0.1            & 67.8                      \\
		CORAL     & 65.3 $\pm$ 0.4            & 54.4 $\pm$ 0.5            & 76.5 $\pm$ 0.1            & 78.4 $\pm$ 0.5            & 68.6                      \\
		MMD       & 60.4 $\pm$ 0.2            & 53.3 $\pm$ 0.3            & 74.3 $\pm$ 0.1            & 77.4 $\pm$ 0.6            & 66.4                      \\
		Mixstyle  & 51.1 $\pm$ 0.3            & 53.2 $\pm$ 0.4            & 68.2 $\pm$ 0.7            & 69.2 $\pm$ 0.6            & 60.4                      \\
		RDM       & 61.1 $\pm$ 0.4            & 55.1 $\pm$ 0.3            & 75.7 $\pm$ 0.5            & 77.3 $\pm$ 0.3            & 67.3                      \\
		TCRI      & 62.9 $\pm$ 0.6            & 54.0 $\pm$ 0.0            & 76.5 $\pm$ 0.5            & 78.0 $\pm$ 0.4            & 67.8                      \\
		I$^3$C    & \textbf{67.5 $\pm$ 0.8}   & 56.1 $\pm$ 0.4            & 77.5 $\pm$ 0.4            & \underline{79.8 $\pm$ 0.4}& \underline{70.2}          \\
		GGA       & 64.3 $\pm$ 0.1            & 54.4 $\pm$ 0.2            & 76.5 $\pm$ 0.3            & 78.9 $\pm$ 0.2            & 68.5                      \\
		\midrule
		SAGM      & 64.2 $\pm$ 0.6            & 56.2 $\pm$ 0.4            & 78.2 $\pm$ 0.2            & 79.2 $\pm$ 0.1            & 69.4                      \\
		CRSAM     & 60.8 $\pm$ 3.7            & 56.9 $\pm$ 0.4            & \underline{78.3 $\pm$ 0.5}& 79.5 $\pm$ 0.7            & 68.9                      \\
		FSAM      & 64.7 $\pm$ 0.3            & \underline{57.3 $\pm$ 0.8}& \textbf{78.8 $\pm$ 0.1}   & \textbf{79.9 $\pm$ 0.2}   & \underline{70.2}          \\
		DA-SAM    & 64.2 $\pm$ 0.7            & 53.8 $\pm$ 1.0            & 77.4 $\pm$ 0.2            & 78.1 $\pm$ 0.7            & 68.4                      \\
		CGM       & 65.1 $\pm$ 0.1            & \textbf{58.7 $\pm$ 0.1}   & 78.2 $\pm$ 0.1            & \textbf{79.9 $\pm$ 0.2}   & \textbf{70.5}             \\
		\midrule
		\ours     & \underline{65.7 $\pm$ 0.2}& 56.2 $\pm$ 0.2            & 77.9 $\pm$ 0.1            & 79.4 $\pm$ 0.1            & 69.8                      \\
		\midrule
		\midrule
		\ours\swad& 68.1 $\pm$ 0.1            & 58.1 $\pm$ 0.2            & 79.3 $\pm$ 0.1            & 80.9 $\pm$ 0.2            & 71.6                      \\
		\bottomrule
	\end{tabular}
\end{table}

\begin{table}[t!]
	\centering
	\small
	\caption{Overall results on TerraIncognita Benchmark.}
	\label{tab:app_terraincognita}
	\begin{tabular}{lccccc}
		\toprule 
		\textbf{Methods} & \textbf{L100} & \textbf{L38} & \textbf{L43} & \textbf{L46} & \textbf{Avg} \\
		\midrule
		ERM       & 49.8 $\pm$ 4.4            & 42.1 $\pm$ 1.4            & 56.9 $\pm$ 1.8            & 35.7 $\pm$ 3.9            & 46.1                      \\
		Mixup     & \textbf{59.6 $\pm$ 2.0}   & 42.2 $\pm$ 1.4            & 55.9 $\pm$ 0.8            & 33.9 $\pm$ 1.4            & 47.9                      \\
		DANN      & 51.1 $\pm$ 3.5            & 40.6 $\pm$ 0.6            & 57.4 $\pm$ 0.5            & 37.7 $\pm$ 1.8            & 46.7                      \\
		MLDG      & 54.2 $\pm$ 3.0            & 44.3 $\pm$ 1.1            & 55.6 $\pm$ 0.3            & 36.9 $\pm$ 2.2            & 47.8                      \\
		GroupDRO  & 41.2 $\pm$ 0.7            & 38.6 $\pm$ 2.1            & 56.7 $\pm$ 0.9            & 36.4 $\pm$ 2.1            & 43.2                      \\
		IRM       & 54.6 $\pm$ 1.3            & 39.8 $\pm$ 1.9            & 56.2 $\pm$ 1.8            & 39.6 $\pm$ 0.8            & 47.6                      \\
		VREx      & 48.2 $\pm$ 4.3            & 41.7 $\pm$ 1.3            & 56.8 $\pm$ 0.8            & 38.7 $\pm$ 3.1            & 46.3                      \\
		EQRM      & 47.9 $\pm$ 1.9            & 45.2 $\pm$ 0.3            & 59.1 $\pm$ 0.3            & 38.8 $\pm$ 0.6            & 47.8                      \\
		Fish      & -                         & -                         & -                         & -                         & 45.1                      \\
		Fishr     & 50.2 $\pm$ 3.9            & 43.9 $\pm$ 0.8            & 55.7 $\pm$ 2.2            & 39.8 $\pm$ 1.0            & 47.4                      \\
		CORAL     & 51.6 $\pm$ 2.4            & 42.2 $\pm$ 1.0            & 57.0 $\pm$ 1.0            & 39.8 $\pm$ 2.9            & 47.7                      \\
		MMD       & 41.9 $\pm$ 3.0            & 34.8 $\pm$ 1.0            & 57.0 $\pm$ 1.9            & 35.2 $\pm$ 1.8            & 42.2                      \\
		Mixstyle  & 54.3 $\pm$ 1.1            & 34.1 $\pm$ 1.1            & 55.9 $\pm$ 1.1            & 31.7 $\pm$ 2.1            & 44.0                      \\
		RDM       & 52.9 $\pm$ 1.2            & 43.1 $\pm$ 1.0            & 58.1 $\pm$ 1.3            & 36.1 $\pm$ 2.9            & 47.6                      \\
		TCRI      & 58.9 $\pm$ 1.6            & 45.0 $\pm$ 1.0            & 59.3 $\pm$ 0.2            & 41.5 $\pm$ 0.5            & \underline{51.2}          \\
		I$^3$C    & 57.0 $\pm$ 3.5            & 43.2 $\pm$ 2.4            & 56.4 $\pm$ 1.7            & 41.9 $\pm$ 1.3            & 49.6                      \\
		GGA       & 55.9 $\pm$ 0.1            & \underline{45.5 $\pm$ 0.1}& 59.7 $\pm$ 0.1            & 41.5 $\pm$ 0.1            & 50.7                      \\
		\midrule
		SAGM      & 52.2 $\pm$ 3.9            & 42.3 $\pm$ 0.2            & \underline{59.9 $\pm$ 0.3}& 39.9 $\pm$ 2.2            & 48.6                      \\
		CRSAM     & 50.8 $\pm$ 0.5            & 35.3 $\pm$ 1.1            & 56.8 $\pm$ 0.1            & 38.4 $\pm$ 1.4            & 45.3                      \\
		FSAM      & 47.7 $\pm$ 3.1            & 39.3 $\pm$ 3.6            & 57.8 $\pm$ 1.7            & 39.5 $\pm$ 2.1            & 46.1                      \\
		DA-SAM    & \underline{59.0 $\pm$ 0.6}& 39.2 $\pm$ 1.1            & 58.5 $\pm$ 1.9            & \underline{43.3 $\pm$ 1.5}& 50.0                      \\
		CGM       & 54.3 $\pm$ 1.4            & 43.2 $\pm$ 1.9            & 57.4 $\pm$ 0.5            & 38.2 $\pm$ 0.9            & 48.3                      \\
		\midrule
		\ours     & 58.5 $\pm$ 2.0            & \textbf{50.2 $\pm$ 0.5}   & \textbf{61.1 $\pm$ 0.7}   & \textbf{44.5 $\pm$ 0.0}   & \textbf{53.6}             \\
		\midrule
		\midrule
		\ours\swad& 60.8 $\pm$ 1.1            & 50.6 $\pm$ 1.5            & 60.7 $\pm$ 0.4            & 44.9 $\pm$ 0.3            & 54.3                      \\
		\bottomrule
	\end{tabular}
\end{table}

\begin{table}[t!]
	\centering
	\small
	\caption{Overall results on DomainNet Benchmark.}
	\label{tab:app_domainnet}
		\begin{tabular}{lccccccc}
			\toprule
			\textbf{Methods} & \textbf{C} & \textbf{I} & \textbf{P} & \textbf{Q} & \textbf{R} & \textbf{S} & \textbf{Avg} \\
			\midrule
			ERM       & 58.1 $\pm$ 0.3            & 18.8 $\pm$ 0.3            & 46.7 $\pm$ 0.3            & 12.2 $\pm$ 0.4            & 59.6 $\pm$ 0.1            & 49.8 $\pm$ 0.4            & 40.9                      \\
			Mixup     & 55.7 $\pm$ 0.3            & 18.5 $\pm$ 0.5            & 44.3 $\pm$ 0.5            & 12.5 $\pm$ 0.4            & 55.8 $\pm$ 0.3            & 48.2 $\pm$ 0.5            & 39.2                      \\
			DANN      & 53.1 $\pm$ 0.2            & 18.3 $\pm$ 0.1            & 44.2 $\pm$ 0.7            & 11.8 $\pm$ 0.1            & 55.5 $\pm$ 0.4            & 46.8 $\pm$ 0.6            & 38.3                      \\
			MLDG      & 59.1 $\pm$ 0.2            & 19.1 $\pm$ 0.3            & 45.8 $\pm$ 0.7            & 13.4 $\pm$ 0.3            & 59.6 $\pm$ 0.1            & 50.2 $\pm$ 0.4            & 41.2                      \\
			GroupDRO  & 47.2 $\pm$ 0.5            & 17.5 $\pm$ 0.4            & 33.8 $\pm$ 0.5            & 9.3 $\pm$ 0.3             & 51.6 $\pm$ 0.4            & 40.1 $\pm$ 0.6            & 33.2                      \\
			IRM       & 48.5 $\pm$ 2.8            & 15.0 $\pm$ 1.5            & 38.3 $\pm$ 4.3            & 10.9 $\pm$ 0.5            & 48.2 $\pm$ 5.2            & 42.3 $\pm$ 3.1            & 33.9                      \\
			VREx      & 47.3 $\pm$ 3.5            & 16.0 $\pm$ 1.5            & 35.8 $\pm$ 4.6            & 10.9 $\pm$ 0.3            & 49.6 $\pm$ 4.9            & 42.0 $\pm$ 3.0            & 33.6                      \\
			EQRM      & 56.1 $\pm$ 1.3            & 19.6 $\pm$ 0.1            & 46.3 $\pm$ 1.5            & 12.9 $\pm$ 0.3            & 61.1 $\pm$ 0.0            & 50.3 $\pm$ 0.1            & 41.1                      \\
			Fish      & -                         & -                         & -                         & -                         & -                         & -                         & 42.7                      \\
			Fishr     & 58.2 $\pm$ 0.5            & 20.2 $\pm$ 0.2            & 47.7 $\pm$ 0.3            & 12.7 $\pm$ 0.2            & 60.3 $\pm$ 0.2            & 50.8 $\pm$ 0.1            & 41.7                      \\
			CORAL     & 59.2 $\pm$ 0.1            & 19.7 $\pm$ 0.2            & 46.6 $\pm$ 0.3            & 13.4 $\pm$ 0.4            & 59.8 $\pm$ 0.2            & 50.1 $\pm$ 0.6            & 41.5                      \\
			MMD       & 32.1 $\pm$ 13.3           & 11.0 $\pm$ 4.6            & 26.8 $\pm$ 11.3           & 8.7 $\pm$ 2.1             & 32.7 $\pm$ 13.8           & 28.9 $\pm$ 11.9           & 23.4                      \\
			Mixstyle  & 51.9 $\pm$ 0.4            & 13.3 $\pm$ 0.2            & 37.0 $\pm$ 0.5            & 12.3 $\pm$ 0.1            & 46.1 $\pm$ 0.3            & 43.4 $\pm$ 0.4            & 34.0                      \\
			RDM       & 62.1 $\pm$ 0.2            & 20.7 $\pm$ 0.1            & 49.2 $\pm$ 0.4            & 14.1 $\pm$ 0.2            & 63.0 $\pm$ 1.3            & 51.4 $\pm$ 0.1            & 43.4                      \\
			TCRI      & 58.6 $\pm$ 0.3            & 18.6 $\pm$ 0.1            & 49.4 $\pm$ 0.2            & 12.9 $\pm$ 0.1            & 61.5 $\pm$ 0.2            & 50.8 $\pm$ 0.1            & 42.0                      \\
			I$^3$C    & 59.4 $\pm$ 0.7            & 20.8 $\pm$ 0.4            & 49.1 $\pm$ 1.1            & 13.2 $\pm$ 0.4            & 61.8 $\pm$ 0.4            & 51.1 $\pm$ 0.8            & 42.6                      \\
			GGA       & \underline{64.0 $\pm$ 0.2}& \textbf{22.2 $\pm$ 0.3}   & \underline{51.7 $\pm$ 0.1}& 14.3 $\pm$ 0.2            & 64.1 $\pm$ 0.4            & \underline{54.3 $\pm$ 0.3}& \underline{45.1}          \\
			\midrule
			SAGM      & 63.6 $\pm$ 0.5            & 21.6 $\pm$ 0.2            & 51.4 $\pm$ 0.4            & 14.2 $\pm$ 0.3            & \underline{64.2 $\pm$ 0.2}& 53.1 $\pm$ 0.2            & 44.7                      \\
			CRSAM     & 62.9 $\pm$ 0.3            & 20.7 $\pm$ 0.2            & 50.8 $\pm$ 0.2            & 15.2 $\pm$ 0.4            & 62.5 $\pm$ 0.4            & 53.5 $\pm$ 0.2            & 44.3                      \\
			FSAM      & 63.3 $\pm$ 0.5            & 21.5 $\pm$ 0.1            & 51.6 $\pm$ 0.3            & \underline{15.4 $\pm$ 0.5}& 63.5 $\pm$ 0.2            & \underline{54.3 $\pm$ 0.2}& 44.9                      \\
			DA-SAM    & 63.4 $\pm$ 0.2            & \underline{21.9 $\pm$ 0.2}& 50.6 $\pm$ 0.6            & 14.2 $\pm$ 0.6            & \textbf{64.4 $\pm$ 0.3}   & 52.7 $\pm$ 0.7            & 44.5                      \\
			CGM       & \textbf{65.1 $\pm$ 0.1}   & 21.3 $\pm$ 0.1            & \textbf{52.1 $\pm$ 0.1}   & \textbf{15.8 $\pm$ 0.1}   & 64.1 $\pm$ 0.1            & \textbf{54.9 $\pm$ 0.1}   & \textbf{45.6}             \\
			\midrule
			\ours     & 62.5 $\pm$ 0.5            & 21.6 $\pm$ 0.1            & 50.9 $\pm$ 0.3            & 15.3 $\pm$ 0.1            & 63.2 $\pm$ 0.3            & 52.5 $\pm$ 0.1            & 44.3                      \\
			\midrule
			\midrule
			\ours\swad& 66.5 $\pm$ 0.2            & 24.0 $\pm$ 0.0            & 53.7 $\pm$ 0.1            & 16.4 $\pm$ 0.2            & 65.5 $\pm$ 0.2            & 56.3 $\pm$ 0.1            & 47.1                      \\
			\bottomrule
		\end{tabular}
\end{table}

\end{document}